\documentclass[10pt,twocolumn,letterpaper]{article}

\usepackage[pagenumbers]{cvpr}
\usepackage{algorithm}
\usepackage{algpseudocode}
\makeatletter
\AtBeginDocument{\def\theHALG@line{\thealgorithm.\arabic{ALG@line}}}
\makeatother
\usepackage{listings}
\usepackage{multirow}
\usepackage{placeins}

\lstdefinestyle{appendixcode}{
  basicstyle=\ttfamily\scriptsize,
  breaklines=true,
  breakatwhitespace=false,
  columns=fullflexible,
  keepspaces=true,
  showstringspaces=false,
  aboveskip=0.5\baselineskip,
  belowskip=0.5\baselineskip
}

\usepackage{tcolorbox}
\tcbuselibrary{skins,breakable}
\newcommand{\findingblock}[2]{%
\par\begingroup
\ifdefined\nolinenumbers\nolinenumbers\fi
\begin{tcolorbox}[
  enhanced jigsaw,
  breakable,
  lines before break=3,
  colback=blue!4!white,
  colframe=blue!30!gray!90!black,
  borderline west={1.5pt}{0pt}{blue!30!gray!90!black},
  boxrule=0pt,
  sharp corners,
  boxsep=0pt,
  left=6pt, right=6pt, top=3pt, bottom=4pt,
  before skip=6pt, after skip=6pt,
  pad at break*=3pt,
  title={#1},
  fonttitle=\small\bfseries,
  coltitle=blue!30!gray!90!black,
  colbacktitle=blue!4!white,
  titlerule=0pt,
  lefttitle=6pt, righttitle=6pt, toptitle=4pt, bottomtitle=5pt,
  halign title=flush left,
  fontupper=\small,
]
\begin{itemize}[leftmargin=10pt, labelsep=4pt, itemsep=2pt,
  topsep=0pt, parsep=0pt, partopsep=0pt]
\interlinepenalty=10000
#2
\end{itemize}
\end{tcolorbox}\par
\endgroup
}

\usepackage{microtype}

\definecolor{cvprblue}{rgb}{0.10,0.33,0.55}
\usepackage[bookmarksnumbered,breaklinks,colorlinks,allcolors=cvprblue]{hyperref}

\makeatletter
\patchcmd{\@maketitle}{\vskip .375in}{\vskip .15in}{}{}
\patchcmd{\@maketitle}{\vspace*{24pt}}{\vspace*{12pt}}{}{}
\apptocmd{\@maketitle}{%
  \vspace{-14pt}
  \noindent\makebox[\textwidth]{%
    \begin{minipage}{0.81\textwidth}
      \captionsetup{type=figure}
      \includegraphics[width=\linewidth]{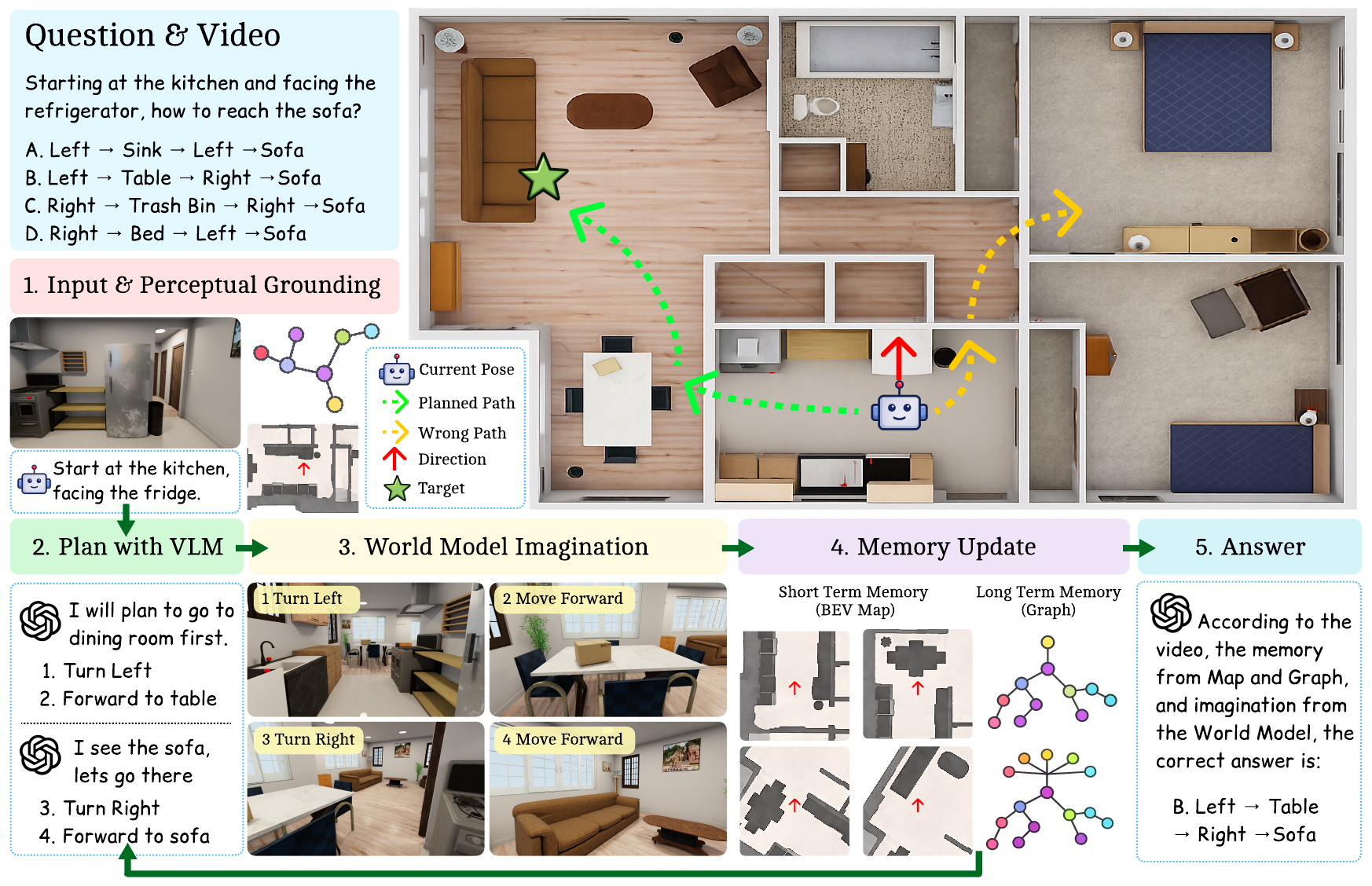}
\caption{Route planning with LSM-VLM. The scene graph identifies the landmarks in the question, and the local map encodes free space. When the video lacks a suitable view, a world model renders views along a planned path. The model uses the retained views and updated memory to choose a route via the table (option B).}
\label{fig:teaser}

    \end{minipage}%
  }\par\bigskip
}{}{\PackageError{preprint}{Cannot attach the overview to the title}{}}
\makeatother

\renewenvironment{abstract}{\section*{Abstract}\itshape\noindent}{\par}
\newcommand{\ourmethod}{\textsc{LSM-VLM}\xspace}

\title{LSM-VLM: Combining Long- and Short-Term Memory\texorpdfstring{\\}{ }with a World Model for 3D Spatial Reasoning}
\newcommand{\bylineauthor}[3]{%
  \href{https://openreview.net/profile?id=~#2}{\textcolor{black}{#1}}\textsuperscript{#3}}
\author{%
  \bylineauthor{Jiageng Liu}{Jiageng_Liu1}{1}\quad
  \bylineauthor{Nirav Savaliya}{Nirav_Savaliya1}{2}\quad
  \bylineauthor{Faizan Siddiqui}{Faizan_Siddiqui1}{2}\quad
  \bylineauthor{Sahith Reddy Chada}{Sahith_Reddy_Chada1}{2}\quad
  \bylineauthor{Enna Sachdeva}{Enna_Sachdeva2}{2}\\[5pt]
  {\normalsize\textsuperscript{1}\,University of California, Los Angeles\qquad
  \textsuperscript{2}\,Honda Research Institution US}}

\makeatletter
\providecommand{\@LN}[2]{}
\providecommand{\@LN@col}[1]{}
\hypersetup{pdftitle={\@title},
  pdfauthor={Jiageng Liu, Nirav Savaliya, Faizan Siddiqui, Sahith Reddy Chada, Enna Sachdeva}}
\makeatother

\begin{document}
\maketitle
\raggedbottom
\clubpenalty=10000

\begin{abstract}
A video can show every object in a question yet omit the viewpoint needed to answer it.
LSM-VLM\iftoggle{cvprfinal}{\footnote{\href{https://lsm-vlm.github.io/demo/}{\nolinkurl{https://lsm-vlm.github.io/demo}}}}{} combines a long-term scene graph with a short-term bird's-eye-view map for 3D spatial reasoning.
A vision-language model selects a target node in the graph. If the video covers the target pose, the system retrieves a frame. Otherwise, a world model generates views along a path planned on the map.
To limit the effect of hallucinations, we update map cells using geometric confidence and admit objects to the graph only when the map supports them.
Reusing observed views reduces world-model calls from 2.4 to 1.7 per question on VSI-Bench.
With Qwen3-VL-8B, LSM-VLM scores 69.2\% on VSI-Bench and 63.6\% on SQA3D.
It gains 7.7 points over the fine-tuned backbone on VSI-Bench, including 27.4 on relative direction and 18.8 on route planning.
\end{abstract}

\section{Introduction}
\emph{If I stand by the chair and face the refrigerator, where is the washing machine?} To answer, an agent must locate all three objects and express their positions in the requested frame of reference.
An egocentric video may show the objects at different times and from different angles~\cite{ma2023sqa3d,hong20233dllm,huang2024leo,yang2025thinking}.
A \emph{cognitive map} organizes these observations into a representation of object locations, spatial structure, and semantic relations~\cite{okeefe1978hippocampus,yang2025thinking,cog3dmap2026}.

Vision-language models (VLMs) typically reason over sequences of image or video tokens. As the video grows longer, it becomes harder to retain the observations relevant to a particular question~\cite{yang2025thinking,zheng2025video3dllm,zheng2025vgllm,wu2025spatialmllm}.
Even a complete record of the trajectory may leave gaps in coverage when a question requires a new viewpoint~\cite{chen2024spatialvlm,cheng2024spatialrgpt,cai2024spatialbot,zhang2026generalization}.

To mitigate long-context limitations, many methods attempt to maintain and update a compact, structured spatial memory.
Some approaches use bird's-eye-view (BEV) maps as memory~\cite{qi2026gpt4scene,bevllm2025,video2layout2025}, some use scene graphs~\cite{gu2024conceptgraphs,zemskova20243dgraphllm,saxena2024grapheqa}, and others use latent or recurrent memory tokens~\cite{liu2025vlm2,yang20253dmem,amfvlm2026}.
However, large standalone BEV maps can be difficult for VLMs to interpret semantically, while graphs and latent memory tokens are often too abstract to preserve fine-grained local details.

World models offer one way to reason about gaps in viewpoint coverage.
By generating plausible observations from queried viewpoints, a world model provides a form of \emph{imagination}, allowing an agent to inspect what it might see after changing pose~\cite{ha2018worldmodels,hafner2024dreamerv3,openai2024sora,deepmind2024genie2}.
Recent camera-conditioned diffusion and novel-view synthesis models can provide such queried views~\cite{liu2023zero123,sargent2024zeronvs,gao2024cat3d,wang2024motionctrl,zhou2025seva},
and test-time imagination methods have begun to use them for spatial reasoning~\cite{yin2025mindjourney,cong2025visa}.
Generating views is costly and can introduce redundant frames or hallucinated objects.

Consider a route from a kitchen to a sofa (Fig.~\ref{fig:teaser}). The video may show both the sofa and the table along the way, yet omit the view from the turn at the table. A scene graph can identify the landmarks, while a local map shows where the agent can move. A generated view can help resolve the turn, but an invented obstacle could also block a valid route in memory.

We propose \ourmethod{}, a framework for 3D spatial visual question answering (VQA) that uses these two forms of memory to decide when to generate a view and which predictions to retain.
The VLM selects a target node in the scene graph. If the input video already covers the corresponding pose, the system retrieves the closest matching frame.
Otherwise, a planner traces a path on the BEV map, and a world model generates views along that path.
The map updates at each step according to the confidence of the reconstructed geometry. The graph updates less often and admits candidate objects only when the map supports their location and class.
The VLM can then use the revised memory to select another target or answer the question.

Our contributions are threefold.
\begin{itemize}
    \item We combine a persistent scene graph with an agent-centered BEV map to represent object identity and local geometry for viewpoint selection and reasoning.
    \item We couple selective view generation with confidence-aware memory updates. Reusing observed views reduces world-model calls from 2.4 to 1.7 per question relative to always generating at the planned pose.
    \item With Qwen3-VL-8B~\cite{qwen3vl2025}, \ourmethod{} scores 69.2\% on VSI-Bench~\cite{yang2025thinking} and 63.6\% on SQA3D~\cite{ma2023sqa3d}. Ablations show the largest gains over the fine-tuned backbone on relative direction and route planning.
\end{itemize}

\section{Related Work}

\subsection{VLMs for Spatial VQA}
Spatial VQA has evolved from 3D-input benchmarks and 3D-aware models~\cite{azuma2022scanqa,ma2023sqa3d,zhu20233dvista,hong20233dllm} toward methods that inject 3D awareness into 2D VLMs through spatial QA synthesis, depth modules, or RGB-D conditioning~\cite{chen2024spatialvlm,cheng2024spatialrgpt,cai2024spatialbot}. 
Recent video-based studies have further exposed the difficulty of metric and configurational reasoning for modern MLLMs~\cite{yang2025thinking}, leading to approaches based on position-aware tokens, implicit 3D priors, reconstruction-based tuning, and BEV representations~\cite{zheng2025video3dllm,zheng2025vgllm,fan2026vlm3r,qi2026gpt4scene}. 
ESI-Bench~\cite{hong2026esibench} evaluates how agents gather evidence for spatial reasoning by moving through a scene and manipulating objects.
However, most existing video-based spatial VQA models reason passively over the observed trajectory alone, without jointly integrating active viewpoint imagination and persistent structured spatial memory, which limits their ability to handle layout, visibility, and cross-view reasoning.

\subsection{World Models}
World models learn predictive representations of environment dynamics~\cite{ha2018worldmodels,hafner2024dreamerv3}, with recent video world models spanning pixel-space generation and latent-space prediction~\cite{openai2024sora,deepmind2024genie2,assran2025vjepa2}.
For spatial reasoning, a relevant branch is camera-controlled novel view synthesis, where diffusion models generate object- or scene-level views from specified camera poses~\cite{liu2023zero123,sargent2024zeronvs,gao2024cat3d,he2024cameractrl,watson2024_4dim}. 
We adopt Stable Virtual Camera~\cite{zhou2025seva}, which produces 3D-consistent novel views from arbitrary input images and target cameras, as our goal-conditioned world model. 
Unlike recent methods that use imagined views or distilled world-model priors for spatial reasoning~\cite{yin2025mindjourney,cong2025visa,dyva2025,spa3r2026}, our approach performs question-conditioned, memory-grounded imagination and consolidates the synthesized evidence into a dual memory for subsequent reasoning.

\subsection{Memory Mechanisms for Spatial Reasoning}
Spatial reasoning benefits from memory mechanisms that aggregate evidence across time and viewpoints into a coherent representation. 
Prior work has explored cognitive maps for MLLMs~\cite{yang2025thinking,cog3dmap2026,video2layout2025,veme2025}, structured 3D scene memories~\cite{gu2024conceptgraphs,zemskova20243dgraphllm,saxena2024grapheqa,yang20253dmem}, and long-horizon video memories such as working/episodic memory, memory folding, or BEV reconstruction~\cite{liu2025vlm2,amfvlm2026,qi2026gpt4scene}. 
However, most methods commit to a single memory modality and do not explicitly address how to absorb noisy evidence from generative world models without error accumulation. 
Our approach instead maintains a persistent dual memory that selectively consolidates simulated spatial evidence for robust cross-view reasoning.

\section{Method}

\begin{figure*}[!t]
    \centering
    \includegraphics[width=0.96\textwidth]{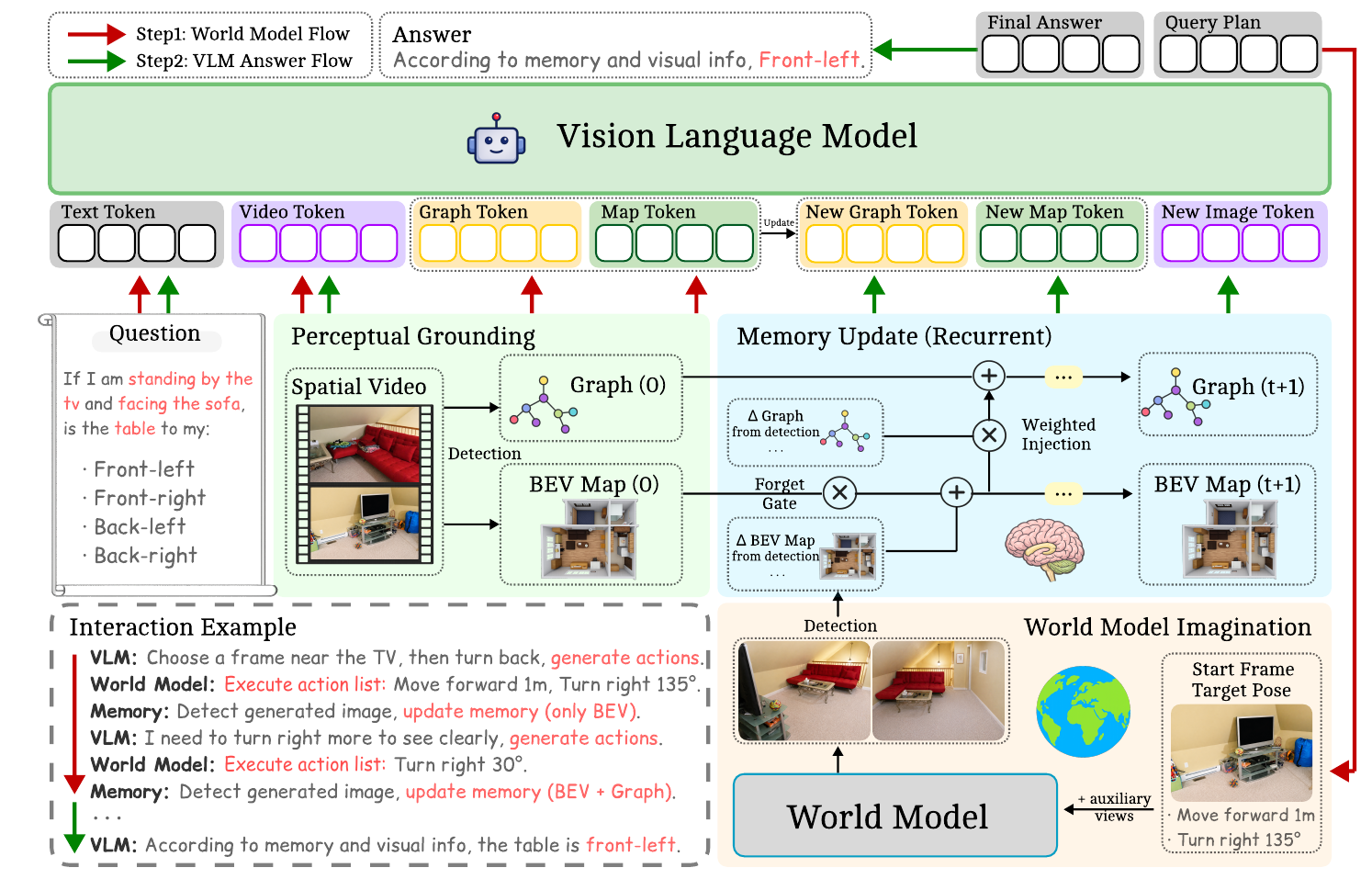}
    \caption{LSM-VLM inference. The red arrows trace viewpoint selection and memory updates. The VLM selects a target node, and a planner computes actions on the BEV map. For uncovered targets, the world model generates views along the path. The green arrows show how the VLM reads the retained views and updated memory to answer the question. The dialogue illustrates the interaction schematically.}
    \label{fig:pipeline}
\end{figure*}

\subsection{Overview}
\label{sec:method-overview}
Given an egocentric video $\mathcal{V}=(I_1,\dots,I_T)$ and a spatial question $q$, \ourmethod{} predicts an answer $a$ (Fig.~\ref{fig:pipeline}).
We first reconstruct a scene graph and a BEV map from the video (Sec.~\ref{sec:perceptual-grounding}).
The VLM then selects a target, and the system retrieves or synthesizes views of it (Sec.~\ref{sec:world-imagination}).
After each successful round, the system updates the memory for the next round. The VLM answers once, at the end of the loop (Sec.~\ref{sec:memory-consolidation}).
We train the VLM to read both memory representations in two stages (Sec.~\ref{sec:training}).

\subsection{Perceptual Grounding with Dual Cognitive Memory}
\label{sec:perceptual-grounding}

\paragraph{Structured spatial memory.}
To capture both global semantic relations and fine-grained local geometry, \ourmethod maintains a dual cognitive memory: a scene graph as long-term semantic memory and a BEV map as short-term spatial memory.
After reconstructing the input video with VGGT~\cite{vggt} and parsing semantics with SAM3~\cite{sam3}, the system initializes $\mathcal{M}_0 = \{G_0, B_0\}$.

\paragraph{BEV map.}
VLMs reason poorly over global BEV representations, so we keep the map local: as shown in Fig.~\ref{fig:pipeline}, it is always centered on the agent, with the agent's heading pointing up.
$B_0=(B_0^{\mathrm{occ}},B_0^{\mathrm{sem}})$ comprises two grids of size $H\times W$ ($161\times 161$ cells at $0.05\,\mathrm{m/cell}$): occupancy $B_0^{\mathrm{occ}}\in\{0,1\}^{H\times W}$ and semantic labels $B_0^{\mathrm{sem}}\in\{0,\dots,C\}^{H\times W}$ under NYU40~\cite{Silberman:ECCV12}, with $C=40$ and 0 denoting no assigned label.
For VLM encoding, a 3-channel RGB occupancy rendering is concatenated with $C$ one-hot semantic channels; a cell-wise confidence $C_0\in[0,1]^{H\times W}$ is kept separately for memory consolidation.
A local map avoids the redundancy of a global one and keeps the left--right and front--behind structure that direction questions depend on.
The BEV map thus serves as a short-term, local, and viewpoint-sensitive geometric memory.

\paragraph{Scene graph.}
The scene graph is stored as structured JSON,
$
G_0=(\mathcal{O}_0\cup\{a_0^{\mathrm{agent}}\},\mathcal{R}_0),
$
where $\mathcal{O}_0=\{o_i\}_{i=1}^{N_0}$ are object nodes and $\mathcal{R}_0=\{r_{ij}\}$ are spatial relations as defined in 3DSSG~\cite{wald2020learning}.
Each object node
$
o_i = (c_i, \mathbf{p}_i^w, \mathbf{e}_i^w, s_i, \mathbf{z}_i)
$
holds the object name $c_i$, its center $\mathbf{p}_i^w=(x_i,y_i)$ in the world frame, its oriented extent $\mathbf{e}_i^w=(w_i,h_i,\psi_i)$, a confidence score $s_i$, and a semantic encoding $\mathbf{z}_i$ under NYU40.
The agent node $a_0^{\mathrm{agent}}$ (A0 in the JSON schema) stores the world-frame position and heading $(x_0^a,y_0^a,\psi_0^a)$ and participates in agent--object relations.
The graph is compact and persists over the whole video, which supports relational reasoning over long horizons.
The shared taxonomy and explicit coordinates align the graph with the BEV map, so the two form one spatial memory for the VLM.

\subsection{World Model for Spatial Evidence Completion}
\label{sec:world-imagination}

\paragraph{Target pose prediction.}
Before the first round, the VLM grounds the question's anchors (standing location, facing reference, and queried object) in the scene graph.
At round $t$, it uses the question $q$, video $\mathcal{V}$, previously retained views $\tilde{\mathcal{I}}_{<t}$, and memory $\mathcal{M}_t=\{G_t,B_t\}$ to select a target node and decide whether another round will be needed.
We denote node selection and the subsequent construction of camera poses jointly by
\[
(\mathcal{P}_t, p_t^\star)
=
\mathrm{VLM}_{\theta}^{\mathrm{pose}}
(q,\mathcal{V},\tilde{\mathcal{I}}_{<t},\mathcal{M}_t).
\]
Each pose $p_t^j=(x_t^j,y_t^j,\phi_t^j)$ lies in the local BEV frame.
The target pose $p_t^\star$ is at the selected node and faces the reference object when specified. The start pose $p_t^0$ matches the question's standpoint, and $p_t^1,p_t^2,p_t^3$ provide auxiliary views associated with the target and anchors.

\paragraph{Retrieval and planning.}
If an observed camera pose lies within $1.0\,\mathrm{m}$ and $45^\circ$ in yaw of $p_t^\star$, we retrieve the closest matching frame and skip generation. Otherwise, a planner finds a shortest feasible path on the BEV map and converts it into an action sequence
\[
\mathcal{A}_t=(a_t^1,\dots,a_t^{L_t})
=
\mathrm{Plan}(B_t,p_t^0,p_t^\star),
\]
where each action $a_t^\ell$ is taken from the navigation action space and $L_t$ is the number of planned steps.
The action list guides the world model along the trajectory toward the target viewpoint.

\paragraph{World model imagination and detection.}
Conditioned on the observations at $\mathcal{P}_t$ and the action list, the world model acts as a goal-conditioned simulator and synthesizes a short rollout toward the target pose:
\[
\tilde{\mathcal{V}}_t
=
\mathcal{W}_{\psi}(\mathcal{I}_{\mathcal{P}_t}, \mathcal{A}_t),
\]
where $\mathcal{I}_{\mathcal{P}_t}=(I(p_t^0),I(p_t^1),I(p_t^2),I(p_t^3))$ and $\tilde{\mathcal{V}}_t=(\tilde I_t^1,\dots,\tilde I_t^{K_t})$; the frame count $K_t$ can differ from $L_t$ because an action may span several frames.
We then apply the perception pipeline $\Phi_{\mathrm{det}}$ of perceptual grounding to the rollout.
VGGT provides camera-aware geometric reconstruction, and SAM3 extracts object-level masks and semantic detections.
These predictions are converted into candidate updates
\[
(\Delta B_t,\Delta G_t,R_t)
=
\Phi_{\mathrm{det}}(\tilde{\mathcal{V}}_t),
\]
where $\Delta B_t$ and $\Delta G_t$ are proposed updates to the BEV and graph memories and $R_t$ is the confidence of the detected evidence.
These candidates are not written into memory directly; they pass through the consolidation module below.

\subsection{Confidence-Aware Memory Consolidation and Cross-View Reasoning}
\label{sec:memory-consolidation}

Imagined observations provide complementary evidence but may contain synthesis artifacts.
We therefore consolidate them through a confidence-aware gated update of both memories.

\paragraph{Memory update.}
Given the current memory $\mathcal{M}_t=\{G_t,B_t\}$ and the candidates $(\Delta G_t,\Delta B_t,R_t)$, we update the BEV map and the scene graph asynchronously with step intervals $\tau_B$ and $\tau_G$ ($\tau_B \le \tau_G$).
For the BEV map, let $C_t$ be the stored cell confidence. A forget gate $f_B(\cdot)$ keeps the reliable cells of $(B_t,C_t)$ and drops low-confidence ones, independently of $\Delta B_t$, while $i_B(\cdot)$ prepares candidate values and confidence for injection:
\[
(B_{t+1},C_{t+1}) = f_B(B_t,C_t) \oplus_B i_B(\Delta B_t,R_t).
\]
Both branches return values with confidence. The operator $\oplus_B$ selects, per cell, the value with the higher confidence (the old value on ties) rather than averaging category indices, and carries its confidence forward: decayed for retained cells, the candidate confidence for replacements, and zero for forgotten cells that are not replaced.
Before fusion, the rollout geometry is registered to the metric memory frame by $\mathrm{Sim}(3)$ alignment over the shared anchor views $\mathcal{I}_{\mathcal{P}_t}$ and projected into the current agent-centric BEV frame.

The scene graph is long-term memory, so its candidates are not committed directly.
Every $\tau_G$ steps, a graph input gate admits only candidates confirmed by the BEV memory:
\[
G_{t+1}
=
G_t
+
i_G(G_t,B_{t+1},\Delta G_t,R_t).
\]
Here $B_{t+1}$ is the consolidated BEV memory after recurrent updates, not a single-step observation, so $i_G(\cdot)$ verifies each candidate against accumulated multi-step occupancy and semantic consistency before committing it.

\paragraph{Cross-view reasoning.}
We keep retrieved frames and filter generated views by geometric confidence. We re-center memory on the standpoint described in the question, or on the target pose if no standpoint is specified.
The loop stops when the VLM signals completion, a round adds no view, or four rounds have elapsed. After $\hat t$ successful rounds and a final check of pending graph candidates, the VLM answers once:
\[
a=\mathrm{VLM}_{\theta}^{\mathrm{ans}}
(q,\mathcal{V},\tilde{\mathcal I}_{<\hat t},\mathcal{M}_{\hat t}).
\]
The gates limit the propagation of generated errors, but incorrect objects can persist in regions with little observed evidence.

\subsection{Two-Stage Training}
\label{sec:training}

To align the VLM with BEV maps and scene graphs, we train it in two stages on the ScanNet~\cite{scannet} and ScanNet++~\cite{scannet++} portion of VSI-590K~\cite{yang2025cambrians}: 231K question--answer pairs over 2{,}057 scenes, each paired with the BEV map and scene graph of its scene.
Both stages use this data, and Stage~2 additionally uses the official training split of SQA3D~\cite{ma2023sqa3d}.
The training scenes are disjoint from the evaluation scenes of VSI-Bench and SQA3D.

\paragraph{Stage 1: modality alignment.}
We add a map encoder, initialized from ViT-B/16~\cite{vit-b}, and a graph encoder, initialized from MiniLM-L6-v2~\cite{wang2020minilmdeepselfattentiondistillation}, each with a projector into the pretrained language space.
The vision tower, language model, and multimodal merger are frozen; only the new encoders and projectors are optimized.

\paragraph{Stage 2: task adaptation.}
Starting from the Stage~1 checkpoint, we apply LoRA~\cite{lora} to the language model.
The map and graph encoders and their projectors remain trainable, while the visual backbone and token embedding layers stay frozen.

\section{Experiments}

\begin{table*}[!htbp]
\centering
\caption{Main results (\%). VSI-Bench Avg.\ is the unweighted mean over eight tasks. SQA3D uses EM-1. Baselines come from the cited papers and may use different frame budgets. For Gemini 3 Pro, we recompute the mean from the eight listed scores (55.1) because the source reports 56.0~\cite{liu2026spatialttt}. Bold marks column maxima and -- indicates unavailable results.}
\scriptsize
\setlength{\tabcolsep}{3.5pt}
\resizebox{\textwidth}{!}{
\begin{tabular}{l|ccccccccc|c}
\toprule
Method & Avg. & Obj. Cnt. & Abs. Dist. & Obj. Size & Room Size & Rel. Dist. & Rel. Dir. & Route Plan & Appr. Order & SQA3D \\
\midrule

\multicolumn{11}{l}{\textit{Proprietary API Models}} \\
GPT-5~\cite{gpt-5,liu2026spatialttt} & 55.0 & 53.3 & 34.4 & 73.3 & 47.5 & 63.7 & 48.6 & 50.2 & 68.9 & -- \\
Gemini 3 Pro~\cite{gemini-3,liu2026spatialttt} & 55.1 & 49.0 & 42.8 & 71.5 & 41.8 & 56.6 & 57.5 & \textbf{61.9} & 60.0 & -- \\
\midrule

\multicolumn{11}{l}{\textit{Open-source General VLMs}} \\
Qwen3-VL-4B~\cite{zhao2026ouroboros,lai2026seeing} & 52.8 & 61.5 & 45.0 & 73.8 & 45.5 & 52.4 & 46.7 & 34.0 & 63.4 & 49.9 \\
Qwen3-VL-8B~\cite{sensenova2026scaling,lai2026seeing} & 57.9 & 67.6 & 47.0 & 76.3 & 61.9 & 58.0 & 51.0 & 35.1 & 66.3 & 50.2 \\
Qwen3-VL-30B-A3B~\cite{spatial4d2026} & 59.5 & 71.5 & 42.5 & \textbf{77.4} & 65.2 & 54.9 & 58.8 & 41.8 & 64.4 & -- \\
\midrule

\multicolumn{11}{l}{\textit{Spatial-Enhanced Models}} \\
Spatial-MLLM-4B~\cite{wu2025spatialmllm} & 47.0 & 65.3 & 34.8 & 63.1 & 45.1 & 41.3 & 46.9 & 33.5 & 46.3 & 55.9 \\
VLM-3R-7B~\cite{fan2026vlm3r} & 60.9 & 70.2 & 49.4 & 69.2 & 67.1 & 65.4 & 80.5 & 45.4 & 40.1 & 60.7 \\
VST-7B~\cite{yang2025vst} & 61.2 & 71.6 & 43.8 & 75.5 & 69.2 & 60.0 & 55.6 & 44.3 & 69.2 & -- \\
Spatial-TTT-2B~\cite{liu2026spatialttt} & 64.4 & 70.8 & 47.8 & 71.7 & 65.9 & 61.8 & 73.0 & 47.4 & 77.0 & -- \\
SenseNova-SI-Qwen3-VL-8B~\cite{sensenova2026scaling} & 64.8 & 71.4 & 48.7 & 76.0 & 69.6 & 65.5 & 72.2 & 43.8 & 71.5 & -- \\
VLM$^2$-7B~\cite{liu2025vlm2} & 68.8 & 72.5 & \textbf{59.6} & 70.8 & 69.9 & \textbf{69.0} & \textbf{87.8} & 52.6 & 68.3 & 60.4 \\
\midrule

\shortstack[l]{\ourmethod{} w/o recurrent\\memory update} & 67.1 & 72.8 & 52.3 & 75.6 & 68.8 & 64.2 & 74.1 & 51.0 & \textbf{78.3} & 52.9 \\
\ourmethod{} (Ours) & \textbf{69.2} & \textbf{73.1} & 53.8 & 75.8 & \textbf{70.0} & 65.2 & 82.8 & 54.9 & \textbf{78.3} & \textbf{63.6} \\
\bottomrule
\end{tabular}
}
\label{tab:main_results}
\vspace{-2mm}
\end{table*}

\subsection{Setup}

\paragraph{Implementation.}
We build on Qwen3-VL-8B-Instruct~\cite{qwen3vl2025} and use Stable Virtual Camera~\cite{zhou2025seva} as the world model; the VLM is trained as described in Sec.~\ref{sec:training}.
Viewpoint prediction and question answering share the adapted VLM, without separate planning supervision.
We sample up to 128 video frames and use greedy decoding. For the full model, we report means over three world-model seeds with a fixed checkpoint (Appendix~\ref{supp:statistical_analysis}). Appendices~\ref{supp:train_details} and~\ref{supp:inference_details} give the training and inference settings.

\paragraph{Benchmarks \& Metrics.}
We evaluate on \textbf{VSI-Bench}~\cite{yang2025thinking} and \textbf{SQA3D}~\cite{ma2023sqa3d}.
VSI-Bench contains over 5K questions on egocentric indoor videos from ScanNet, ScanNet++, and ARKitScenes~\cite{baruch2022arkitscenesdiverserealworlddataset}, in eight tasks covering configuration, measurement, and appearance order.
We report accuracy for multiple-choice tasks, mean relative accuracy for numerical tasks, and their unweighted average over the eight tasks (\textit{Avg.}).
SQA3D is a situated question answering benchmark on ScanNet scenes; we answer from the ScanNet RGB video and the textual situation description, and report exact match (EM-1) on the test split.

\paragraph{Baselines.}
We compare against three groups in Table~\ref{tab:main_results}: \textbf{proprietary API models} (GPT-5~\cite{gpt-5}, Gemini 3 Pro~\cite{gemini-3}); \textbf{open-source general VLMs} (the Qwen3-VL series~\cite{qwen3vl2025}); and \textbf{spatial-enhanced models} that add 3D priors, reconstruction signals, external memory, or large-scale spatial training data (Spatial-MLLM~\cite{wu2025spatialmllm}, VLM-3R~\cite{fan2026vlm3r}, VST~\cite{yang2025vst}, Spatial-TTT~\cite{liu2026spatialttt}, SenseNova-SI~\cite{sensenova2026scaling}, VLM$^2$~\cite{liu2025vlm2}).

\begin{table*}[t]
\centering
\caption{Component ablation on VSI-Bench (8B). \#1: fine-tuned backbone without memory. Mem.: recurrent memory update.}
\label{tab:component}
\scriptsize
\setlength{\tabcolsep}{5pt}
\resizebox{\textwidth}{!}{
\begin{tabular}{c|cccc|c|cccccccc}
\toprule
\# & BEV & Graph & World Model & Mem. & Avg.
& Obj. Cnt. & Abs. Dist. & Obj. Size & Room Size
& Rel. Dist. & Rel. Dir. & Route Plan & Appr. Order \\
\midrule
1 & $\times$      & $\times$      & $\times$      & $\times$      & 61.5
& 68.8 & 51.4 & \textbf{76.3} & 66.2 & 63.8 & 55.4 & 36.1 & 74.3 \\

2 & $\checkmark$  & $\times$      & $\times$      & $\times$      & 61.6
& 70.0 & 51.8 & 75.6 & 66.9 & 62.7 & 56.3 & 33.5 & 75.7 \\

3 & $\times$      & $\checkmark$  & $\times$      & $\times$      & 61.4
& 70.1 & 51.7 & 75.8 & 66.5 & 62.5 & 55.5 & 33.0 & 75.9 \\

4 & $\checkmark$  & $\checkmark$  & $\times$      & $\times$      & 64.3
& 72.8 & 52.3 & 75.5 & 68.7 & 64.7 & 64.8 & 37.1 & \textbf{78.5} \\

5 & $\times$      & $\times$      & $\checkmark$  & $\times$      & 62.6
& 70.4 & 52.3 & 75.4 & 68.8 & 63.7 & 54.7 & 37.1 & \textbf{78.5} \\

6 & $\checkmark$  & $\checkmark$  & $\checkmark$  & $\times$      & 67.1
& 72.8 & 52.3 & 75.6 & 68.8 & 64.2 & 74.1 & 51.0 & 78.3 \\

7 & $\checkmark$  & $\checkmark$  & $\checkmark$  & $\checkmark$  & \textbf{69.2}
& \textbf{73.1} & \textbf{53.8} & 75.8 & \textbf{70.0}
& \textbf{65.2} & \textbf{82.8} & \textbf{54.9} & 78.3 \\
\bottomrule
\end{tabular}
}
\vspace{-2mm}
\end{table*}

\begin{table*}[t]
\centering
\caption{Memory representation and training schedule on VSI-Bench (8B unless indicated, no world model). (a) We vary the map representation while keeping the graph fixed in the three memory variants. (b) Training steps for each stage with both memories.}
\label{tab:rq2}
\scriptsize
\begin{minipage}[t]{0.60\textwidth}
\centering
\setlength{\tabcolsep}{4pt}
\begin{tabular}{l|ccc}
\toprule
Memory given to the VLM & Avg. & Rel. Dir. & Route Plan \\
\midrule
None (\#1) & 61.5 & 55.4 & 36.1 \\
Global north-up BEV + graph & 62.5 & 57.6 & 36.6 \\
Local BEV without semantic channels + graph & 63.4 & 62.1 & 36.6 \\
Local agent-centric BEV + graph (ours, \#4) & \textbf{64.3} & \textbf{64.8} & \textbf{37.1} \\
\bottomrule
\end{tabular}

\vspace{0.4em}
(a) BEV form.
\end{minipage}
\hfill
\begin{minipage}[t]{0.36\textwidth}
\centering
\setlength{\tabcolsep}{5pt}
\begin{tabular}{cc|cc}
\toprule
Stage-1 & Stage-2 & 4B & 8B \\
\midrule
0 & 0 & 52.8 & 57.9 \\
2K & 0 & 57.7 & 56.2 \\
0 & 6K & 60.1 & 62.3 \\
2K & 2K & 60.6 & 61.8 \\
2K & 4K & \textbf{62.5} & 63.7 \\
2K & 6K & 61.4 & \textbf{64.3} \\
\bottomrule
\end{tabular}

\vspace{0.4em}
(b) Training steps.
\end{minipage}
\vspace{-2mm}
\end{table*}

\begin{table*}[t]
\centering
\caption{View selection and inference cost on VSI-Bench (8B). (a) We report scores for covered (Cov.) and uncovered (Uncov.) targets separately. Coverage requires an observed pose within $1.0\,\mathrm{m}$ and $45^\circ$ of the target. (b) Score, mean world-model calls per question, and latency as the round limit increases.}
\label{tab:rq3}
\scriptsize
\begin{minipage}[t]{0.65\textwidth}
\centering
\setlength{\tabcolsep}{3.5pt}
\begin{tabular}{l|ccc|cc|c}
\toprule
Extra evidence & Avg. & Rel. Dir. & Route Plan & Cov. & Uncov. & WM calls \\
\midrule
None (\#4) & 64.3 & 64.8 & 37.1 & 67.3 & 62.1 & 0 \\
Graph solver (no view) & -- & 70.6 & -- & -- & -- & 0 \\
Nearest observed frame & 66.2 & 72.4 & 43.8 & 70.4 & 63.2 & 0 \\
Generate at random pose & 65.0 & 66.9 & 40.2 & 67.2 & 63.4 & 2.4 \\
Always generate at target & 69.0 & 82.5 & 54.6 & 69.9 & 68.3 & 2.4 \\
Retrieve or generate (ours) & \textbf{69.2} & \textbf{82.8} & \textbf{54.9} & 70.5 & 68.2 & 1.7 \\
\bottomrule
\end{tabular}

\vspace{0.4em}
(a) Source of the extra view.
\end{minipage}
\hfill
\begin{minipage}[t]{0.33\textwidth}
\centering
\setlength{\tabcolsep}{5pt}
\begin{tabular}{c|ccc}
\toprule
$T_{\max}$ & Avg. & WM calls & Time (s) \\
\midrule
0 & 64.3 & 0 & 33.8 \\
1 & 68.3 & 0.7 & 53.8 \\
2 & 69.0 & 1.3 & 70.5 \\
4 & \textbf{69.2} & 1.7 & 82.1 \\
\bottomrule
\end{tabular}

\vspace{0.4em}
(b) Rounds and latency.
\end{minipage}
\vspace{-2mm}
\end{table*}

\begin{table*}[t]
\centering
\caption{Memory updates (8B). (a) Errors by write policy. False obj.: committed graph nodes with no ground-truth instance of the same class within $0.75\,\mathrm{m}$. Phantom: injected non-existent objects that reach persistent memory. Flip: questions answered correctly without writing and wrongly with it. (b) BEV and graph update intervals, VSI-Bench Avg.}
\label{tab:rq4}
\scriptsize
\begin{minipage}[t]{0.77\textwidth}
\centering
\setlength{\tabcolsep}{3.5pt}
\begin{tabular}{l|ccc|c|ccc}
\toprule
& \multicolumn{3}{c|}{VSI-Bench} & & \multicolumn{3}{c}{Memory errors (\%, lower is better)} \\
Write policy & Avg. & Rel. Dir. & Route Plan & SQA3D & False obj. & Phantom & Flip \\
\midrule
No write (\#6) & 67.1 & 74.1 & 51.0 & 52.9 & -- & -- & -- \\
Re-anchor only, no write & 67.5 & 76.0 & 51.0 & 60.8 & -- & -- & -- \\
Ungated write & 67.9 & 77.4 & 50.0 & 60.9 & 23.6 & 100.0 & 6.8 \\
BEV gate only & 68.6 & 80.3 & 53.1 & 62.5 & 13.9 & 38.5 & 4.0 \\
BEV and graph gates (ours, \#7) & \textbf{69.2} & \textbf{82.8} & \textbf{54.9} & \textbf{63.6} & 8.4 & 17.3 & 2.7 \\
\bottomrule
\end{tabular}

\vspace{0.4em}
(a) Write policy.
\end{minipage}
\hfill
\begin{minipage}[t]{0.21\textwidth}
\centering
\setlength{\tabcolsep}{6pt}
\begin{tabular}{cc|c}
\toprule
$\tau_B$ & $\tau_G$ & Avg. \\
\midrule
1 & 1 & 68.4 \\
1 & 2 & 68.9 \\
1 & 4 & \textbf{69.2} \\
2 & 2 & 67.9 \\
2 & 4 & 68.5 \\
\bottomrule
\end{tabular}

\vspace{0.4em}
(b) Update intervals.
\end{minipage}
\vspace{-2mm}
\end{table*}

\subsection{RQ1: Which spatial questions benefit from memory and imagination?}

Table~\ref{tab:main_results} reports scores of \textbf{69.2} on VSI-Bench and \textbf{63.6} on SQA3D for \ourmethod{}.
The published Qwen3-VL-8B baseline scores 57.9 on VSI-Bench. To separate the effect of fine-tuning from that of our inference pipeline, we use the fine-tuned backbone in Table~\ref{tab:component} (\#1, 61.5) as the reference for task-level gains.

\paragraph{Gains by task.}
Relative direction improves from 55.4 to 82.8 and route planning from 36.1 to 54.9. Both tasks can require reasoning from a viewpoint absent from the video.
The gains are smaller for absolute distance (+2.4) and room size (+3.8), and object size declines slightly ($-0.5$). These tasks rely on the metric scale of the initial reconstruction.

\paragraph{Comparison with latent memory.}
VLM$^2$ scores higher on both distance tasks and relative direction. \ourmethod{} scores higher on route planning, appearance order, and object size. An explicit map exposes free space for planning, although this cross-model comparison cannot isolate the effect of memory format.

\findingblock{Relative Direction and Route Planning Gain the Most}{
\item Relative direction and route planning improve by 27.4 and 18.8 points over the fine-tuned backbone.
\item In the sequence of ablations (\#1, \#4, \#6, \#7), dual memory adds 2.8 points, extra views add 2.8, and recurrent updates add 2.1.
}

\subsection{RQ2: What form of spatial memory can a VLM read?}

We first disable view generation to isolate how the VLM uses information reconstructed from the input video.

\paragraph{Combining identity and layout.}
Adding only the BEV map (\#2) or only the scene graph (\#3) changes the average by just 0.1 point in either direction.
Together (\#4), they raise the average from 61.5 to 64.3 and relative direction from 55.4 to 64.8.
The graph distinguishes object instances, while the map places them in the surrounding free space.

\paragraph{Effect of the coordinate frame.}
With the graph fixed, replacing the local map with a north-up map reduces relative direction from 64.8 to 57.6 (Table~\ref{tab:rq2}(a)).
Removing the semantic channels from the local map has a smaller effect (62.1). The agent-centered layout appears to help the VLM interpret directions even when the graph provides the agent's heading.

\paragraph{Effect of the training stages.}
In Table~\ref{tab:rq2}(b), encoder alignment alone helps the 4B model but not the 8B model. At the same 6K Stage-2 budget, prior alignment improves both models over Stage-2-only training.

\findingblock{Memory Helps When It Combines Identity and Layout in an Agent-Centric Frame}{
\item Each memory alone changes the average by 0.1 point. Together they add 2.8 points with a local map and 1.0 with a global map.
\item Encoder alignment alone is not sufficient for the 8B model, and the gain appears after the language model is adapted.
\item Static memory improves route planning by just 1.0 point.
}

\subsection{RQ3: When is imagination worth its cost?}

\paragraph{Imagination depends on memory.}
Without map or graph tokens, extra views raise the average by 1.1 points and lower relative direction by 0.7 points (\#5 vs.\ \#1).
With both memories, extra views give the largest gains on relative direction and route planning (\#6 vs.\ \#4).
With a random target pose, the score reaches only 65.0, compared with 69.0 when generating at the planned pose (Table~\ref{tab:rq3}(a)).

\paragraph{Retrieved versus generated views.}
On covered questions, retrieving the nearest frame scores 70.4, compared with 69.9 for generation at the planned pose. On uncovered questions, generation scores 68.3 versus 63.2 for retrieval.
Using coverage to choose between them reduces average world-model calls from 2.4 to 1.7 per question and yields an overall score of 69.2.

\paragraph{Comparison with a geometric solver.}
A solver that computes the answer from graph coordinates improves over the memory-only VLM but remains well below the full model.
A localization error in one of the relevant graph nodes can change the predicted direction.
With an imagined view, the VLM can also use visual evidence when the graph is inaccurate.

\providecommand{\runtimesize}{\scriptsize}
\begin{table}[!htbp]
\centering
\caption{Mean time per question, excluding the initial text-only call that grounds question anchors (Appendix~\ref{supp:prompt}).}
\vspace{0.5mm}
\runtimesize
\setlength{\tabcolsep}{4pt}
\begin{tabular}{lccc}
\toprule
\textbf{Component} & \textbf{Time / Call} & \textbf{Calls} & \textbf{Total Time} \\
\midrule
VLM (128 frames) & 8.2s & 3.4 & 27.88s \\
World Model & 13.8s & 1.7 & 23.46s \\
VGGT (1 frame) & 0.1s & 152.6 & 15.26s \\
SAM3 (1 frame) & 0.1s & 152.6 & 15.26s \\
Memory Update & 0.1s & 2.4 & 0.24s \\
\bottomrule
\end{tabular}
\label{tab:runtime_breakdown}
\vspace{-2mm}
\end{table}

\paragraph{Runtime.}
The timed components take 82.1 seconds per question, about ten times the duration of one video VLM pass (Table~\ref{tab:runtime_breakdown}), and the world model accounts for less than a third of this time.
The largest share is perception, mostly over the observed frames.
That part does not depend on the question, so its result can be reused for all questions about the same video.
A single round raises the score from 64.3 to 68.3 (Table~\ref{tab:rq3}(b)).

\findingblock{Imagination Helps When Memory Selects a View That the Video Does Not Contain}{
\item For covered poses, retrieval performs comparably to generation. On uncovered poses, generation gains 5.1 points over retrieval.
\item Building the memory accounts for more of the runtime than the world model.
\item One round recovers 4.0 of the 4.9 points gained with up to four rounds.
}

\subsection{RQ4: Can imagined evidence be safely written into memory?}

Writing an imagined view into memory makes it available to later planning rounds (\#7 vs.\ \#6).
A generated view may also contain objects that do not exist, and such errors can persist across rounds.
Table~\ref{tab:rq4}(a) compares write policies on the same generated views.
It reports answer accuracy and the amount of wrong content that reaches memory, measured with ground-truth instances and with one injected non-existent object per rollout.

\paragraph{Re-anchoring on SQA3D.}
Re-anchoring re-centers the agent node and the local BEV map on the situation pose and writes no new content.
This change alone raises SQA3D from 52.9 to 60.8, accounting for 7.9 of the 10.7 points gained by the full model.

\paragraph{Writing without a gate.}
Compared with re-anchoring alone, ungated writing improves relative direction by 1.4 points and lowers route planning by 1.0 point. A spurious obstacle can make a valid path appear blocked.

\paragraph{Gating by persistence.}
The BEV and graph candidates are parsed from the same generated view, so a false object appears in both and their agreement cannot confirm it.
Later frames and rollouts let us check whether a detection persists at the same location, although a synthesis error can also recur.
The gate uses this property.
The BEV map is updated at every step and forgets cells that are not observed again, and a graph candidate is committed only after BEV support has accumulated.
This delayed commit admits fewer than half as many injected false objects as gating the BEV map alone.
Table~\ref{tab:rq4}(b) is consistent with this design.
Slowing the BEV updates lowers accuracy at either graph interval, while delaying graph commits does not, and committing the graph at every step is worse.

\paragraph{Remaining errors.}
The full gate still admits 17.3\% of injected objects, compared with 38.5\% when only the BEV map is gated.
Appendix~\ref{supp:case_negative_hallucination} shows how a generated object can enter a cell with no prior evidence and lead to an incorrect turn.

\findingblock{Imagined Evidence Should Be Written into Memory Only After Gating}{
\item The BEV and graph candidates come from the same view, so the gate relies on evidence that persists over time.
\item Ungated writing lowers the route planning score, and generated errors can persist in unobserved regions.
\item Slowing the BEV updates lowers accuracy, while delaying graph commits does not.
}

\section{Conclusion}
\ourmethod{} uses a scene graph and a local BEV map to select viewpoints for spatial question answering. It retrieves an observed frame when possible and otherwise generates views along a planned path.
On VSI-Bench, the fine-tuned backbone scores 61.5, adding both memories raises the score to 64.3, and adding extra views brings it to 67.1. Recurrent memory updates raise the score to 69.2. On SQA3D, re-centering the memory on the situation described in the question accounts for most of the gain over the variant without updates.

\paragraph{Limitations and future work.}
Generated objects can still enter memory where the original video provides little evidence. In our injection test, 17.3\% of the inserted objects survive both gates. Testing whether repeated generations agree in these regions could help detect such errors.
View generation also adds latency. Limiting inference to one round gives a VSI-Bench score of 68.3 in 53.8 seconds per question, compared with 69.2 in 82.1 seconds for up to four rounds.
Finally, our main experiments use Qwen3-VL-8B. The 4B model appears only in the training ablation, so transfer to other model families remains open.

\section*{LLM Usage Statement}
OpenAI Codex was used to improve the clarity, grammar, and readability of the manuscript, to assist with writing and debugging experimental code and executing experiments, and to adapt the LaTeX source and formatting for review and preprint distribution. All AI-generated suggestions, code, and outputs were reviewed and verified by the authors. The experimental design, analysis of results, scientific claims, and final manuscript were determined and validated by the authors. The authors take full responsibility for the content of this work. The research also uses Qwen3-VL as the vision-language backbone and Stable Virtual Camera for question-conditioned novel-view generation, as described in the method and experiments.

\begingroup
  \small
  \IfFileExists{main.bib}{%
    \bibliographystyle{ieeenat_fullname}
    \bibliography{main}
  }{%

  }
\endgroup

\clearpage
\appendix
\providecommand{\mainref}[1]{\ref{#1}}

\makeatletter
\setlength{\@fptop}{0pt}
\setlength{\@dblfptop}{0pt}
\makeatother

\section{Pseudocode for Inference}
\label{supp:code}
Algorithms~\ref{alg:overall}--\ref{alg:update-memory} give the inference procedure of \ourmethod, with the notation of Secs.~\mainref{sec:world-imagination}--\mainref{sec:memory-consolidation} of the main paper. This section adds the details that the algorithms do not spell out.

\paragraph{Rounds and stopping (Algorithm~\ref{alg:overall}).}
In each round, the VLM selects a target node and also outputs a stop flag $\mathrm{stop}_t\in\{0,1\}$. The buffer $\tilde{\mathcal I}$ collects the extra views of all rounds. When the target pose is covered by the video, the retrieved observed frame is used instead of an imagined view. The kept views $\tilde{\mathcal E}_t$ are the final imagined frame or, for relative-direction questions, the observer views of Section~\ref{supp:inference_details}.
Each imagined view $\tilde I_t^k$ receives a confidence $r_t^k\in[0,1]$. We run VGGT jointly on the anchor views $\mathcal{I}_{\mathcal{P}_t}$ and the imagined views, and set $r_t^k$ to the fraction of pixels of $\tilde I_t^k$ whose point confidence is at least the median confidence of the anchor views. An observed frame therefore scores about $0.5$. Views with $r_t^k<\tau_{\mathrm{view}}=0.25$ are discarded, while retrieved observed frames are always kept. If all views of a rollout are discarded, the round adds no view and no candidate updates.
The memory is re-anchored at the situation pose of the question (its standing location, heading toward its facing reference), or at $p_t^\star$ if the question gives no standpoint.
The loop ends when $\mathrm{stop}_t=1$, when a round adds no extra view, or after $T_{\max}=4$ rounds. A round that selects an already used target node adds no view, so it also ends the loop and does not update the memory. The answering call is made once, after the loop.

\paragraph{Pose instantiation (Algorithm~\ref{alg:imagine}).}
Algorithm~\ref{alg:imagine} details the pose prediction $(\mathcal{P}_t,p_t^\star)=\mathrm{VLM}_{\theta}^{\mathrm{pose}}(\cdot)$ of Sec.~\mainref{sec:world-imagination} of the main paper. Before the first round, a text-only VLM call extracts the question anchors and grounds them to graph nodes, and the result is reused in every round. The start pose $p_t^0$ is the observed camera pose that best matches the standpoint of the question, or the observed pose closest to $p_t^\star$ if the question gives no standpoint. The auxiliary poses $p_t^1,p_t^2,p_t^3$ are placed at the grounded and selected nodes in the order target node, facing reference, queried object, standing location, each heading from the start pose toward its node. If there are fewer than three distinct nodes, nodes are reused. $I(p_t^j)$ is the observed frame whose camera pose best matches $p_t^j$. No frame is used twice, so a reused node contributes its next-best frame.

\paragraph{Steps and update intervals (Algorithm~\ref{alg:update-memory}).}
A step is one planned action of the rollout. For relative-direction questions, the sweep rendered at the goal pose (Section~\ref{supp:inference_details}) counts as one more step, so $S_t$ is $L_t$ or $L_t+1$. The frames generated for an action form its step and give its candidates $(\Delta B_t^\ell,\Delta G_t^\ell,R_t^\ell)$. The intervals $\tau_B$ and $\tau_G$ are counted on one step counter $s$, which runs over all rounds of a question without reset. Covered rounds contain no steps, and pending candidates carry over to the next round. The round-level BEV update in Sec.~\mainref{sec:memory-consolidation} of the main paper is the composition of the step updates of that round. BEV grids are aligned to the current agent-centric frame before fusion. Scene-graph positions stay in world coordinates and are projected into the local frame only when $i_G$ queries BEV support.

\begin{algorithm*}[t]
\caption{Overall LSM-VLM Inference}
\label{alg:overall}
\begin{algorithmic}[1]
\Require Egocentric video $\mathcal{V}$, question $q$, maximum rounds $T_{\max}$
\Ensure Final answer $a$

\Statex \textcolor{blue}{$\triangleright$ \textbf{Perceptual Grounding}}
\State Extract geometry, object masks, and semantic labels from $\mathcal{V}$ using VGGT and SAM3, and build the initial scene graph, local BEV map, and cell confidence:
\[
(B_0,G_0,C_0)
\gets
\Phi_{\mathrm{det}}(\mathcal{V}).
\]
\State Initialize dual memory $\mathcal{M}_0 \gets \{G_0,B_0\}$, extra-view buffer $\tilde{\mathcal{I}}_{<0}\gets()$, and step counter $s\gets0$.

\For{$t=0$ \textbf{to} $T_{\max}-1$}

    \Statex \textcolor{blue}{$\triangleright$ \textbf{Evidence Completion Loop (World Model Flow)}}
    \State $(\tilde{\mathcal{V}}_t,\Delta B_t,\Delta G_t,R_t,p_t^\star,\mathrm{stop}_t)
    \gets$
    \Statex \hspace{\algorithmicindent}
    $\textsc{ImagineEvidence}
    (q,\mathcal{V},\tilde{\mathcal{I}}_{<t},\mathcal{M}_t)$.

    \State Select the extra views to keep and append them to the history:
    \[
    \begin{aligned}
    \tilde{\mathcal E}_t&\gets\mathrm{SelectObserverViews}(\tilde{\mathcal V}_t,q,\tau_{\mathrm{view}}),\\
    \tilde{\mathcal I}_{<t+1}&\gets\operatorname{Concat}(\tilde{\mathcal I}_{<t},\tilde{\mathcal E}_t).
    \end{aligned}
    \]
    \If{$\tilde{\mathcal E}_t$ is empty}
        \State \textbf{break}
    \EndIf

    \State Set the re-anchoring pose $p^{\mathrm{sit}}$ to the situation pose of $q$, or to $p_t^\star$ when $q$ describes no standpoint.
    \State $(\mathcal{M}_{t+1},C_{t+1},s)\gets\textsc{UpdateMemory}$
    \Statex \hspace{\algorithmicindent}
    $(\mathcal{M}_t,\Delta B_t,\Delta G_t,C_t,R_t,p^{\mathrm{sit}},s)$.

    \Statex \textcolor{blue}{$\triangleright$ \textbf{Stop Decision (VLM)}}
    \If{the VLM signalled stop ($\mathrm{stop}_t=1$)}
        \State \textbf{break}
    \EndIf
\EndFor
\State Pass the graph candidates that are still pending through the graph input gate $i_G$ and add the confirmed ones to the scene graph.

\Statex \textcolor{blue}{$\triangleright$ \textbf{VLM Answer Flow}}
\State Let $\hat t$ be the number of rounds that updated the memory. Feed the accumulated extra views and the final memory to the VLM once:
\[
a\gets
\mathrm{VLM}_{\theta}^{\mathrm{ans}}
(q,\mathcal{V},\tilde{\mathcal I}_{<\hat t},\mathcal{M}_{\hat t}).
\]
\State \Return $a$.

\end{algorithmic}
\end{algorithm*}
\begin{algorithm*}[t]
\caption{\textsc{ImagineEvidence}: Question-Conditioned Evidence Completion}
\label{alg:imagine}
\begin{algorithmic}[1]
\Require Question $q$, video $\mathcal{V}$, extra-view buffer $\tilde{\mathcal{I}}_{<t}$, memory $\mathcal{M}_t=\{G_t,B_t\}$
\Ensure Extra views $\tilde{\mathcal{V}}_t$, candidate updates $\Delta B_t,\Delta G_t$, confidence $R_t$, target pose $p_t^\star$, stop flag $\mathrm{stop}_t$

\Statex \textcolor{blue}{$\triangleright$ \textbf{Target Pose Prediction ($\mathrm{VLM}_{\theta}^{\mathrm{pose}}$)}}
\State Take the question anchors (standing location, facing reference, queried object), which the VLM extracted from $q$ and grounded to graph nodes once before the first round.
\State Select the target node with the VLM, which also decides whether to explore further after this round:
\[
(n_t,\mathrm{stop}_t)
\gets
\mathrm{VLM}_{\theta}
(q,\mathcal{V},\tilde{\mathcal{I}}_{<t},\mathcal{M}_t).
\]
\State Instantiate the target pose $p_t^\star$ at $n_t$, heading toward the facing reference when the question names one.
\If{$n_t$ repeats the target node of an earlier round}
    \State \Return $((),\varnothing,\varnothing,\varnothing,p_t^\star,\mathrm{stop}_t)$.
\EndIf
\State Instantiate $\mathcal{P}_t=(p_t^0,p_t^1,p_t^2,p_t^3)$: the start pose $p_t^0$ at the observed camera pose that best matches the question standpoint, and $p_t^1,p_t^2,p_t^3$ at the grounded and selected nodes (target node, facing reference, queried object, standing location).

\Statex \textcolor{blue}{$\triangleright$ \textbf{Coverage Check}}
\If{an observed camera pose lies within $1.0\,\mathrm{m}$ and $45^\circ$ of $p_t^\star$}
    \State Retrieve the closest such observed frame $I_t^{\mathrm{cov}}$.
    \State \Return $((I_t^{\mathrm{cov}}),\varnothing,\varnothing,\varnothing,p_t^\star,\mathrm{stop}_t)$.
\EndIf

\Statex \textcolor{blue}{$\triangleright$ \textbf{World Model Rollout}}
\State Plan actions on the current BEV map from start pose $p_t^0$ to target pose $p_t^\star$:
\[
\mathcal{A}_t
\gets
\mathrm{Plan}(B_t,p_t^0,p_t^\star).
\]
\State Retrieve the observations at $\mathcal{P}_t$, each being the observed frame whose camera pose best matches the predicted pose:
\[
\mathcal{I}_{\mathcal{P}_t}
\gets
(I(p_t^0),I(p_t^1),I(p_t^2),I(p_t^3)).
\]
\State Generate imagined rollout:
\[
\tilde{\mathcal{V}}_t
\gets
\mathcal{W}_{\psi}(\mathcal{I}_{\mathcal{P}_t},\mathcal{A}_t).
\]

\Statex \textcolor{blue}{$\triangleright$ \textbf{Candidate Evidence Extraction}}
\State Apply VGGT and SAM3 once to all frames of $\tilde{\mathcal{V}}_t$, and align the rollout VGGT frame to the metric world frame via anchor-view $\mathrm{Sim}(3)$ alignment (Eq.~\eqref{eq:sim3_alignment}).
\State Split the frames of $\tilde{\mathcal{V}}_t$ into the $S_t$ steps, one per action of $\mathcal{A}_t$ and one for the sweep at the goal pose when it is rendered, and convert the aligned points and detections of each step into its candidate memory updates in the current local BEV frame:
\[
(\Delta B_t^\ell,\Delta G_t^\ell,R_t^\ell)_{\ell=1}^{S_t}
\gets
\Phi_{\mathrm{det}}(\tilde{\mathcal{V}}_t).
\]

\State \Return $(\tilde{\mathcal{V}}_t,\Delta B_t,\Delta G_t,R_t,p_t^\star,\mathrm{stop}_t)$.

\end{algorithmic}
\end{algorithm*}

\begin{algorithm*}[t]
\caption{\textsc{UpdateMemory}: Confidence-Aware Memory Consolidation}
\label{alg:update-memory}
\begin{algorithmic}[1]
\Require Current memory $\mathcal{M}_t=\{G_t,B_t\}$, candidate updates $(\Delta B_t^\ell,\Delta G_t^\ell,R_t^\ell)_{\ell=1}^{S_t}$ of the steps of the round, historical confidence $C_t$, situation pose $p^{\mathrm{sit}}$ of the question (the target pose $p_t^\star$ when the question describes no standpoint), step counter $s$
\Ensure Updated memory $\mathcal{M}_{t+1}$, confidence $C_{t+1}$, step counter $s$

\Statex \textcolor{blue}{$\triangleright$ \textbf{Re-anchoring and Coordinate Alignment}}
\State Re-anchor the agent node of $G_t$ at $p^{\mathrm{sit}}$, which defines the current agent-centric frame.
\State Align $B_t$, $C_t$, the pending BEV candidates, and the step candidates $\Delta B_t^\ell,R_t^\ell$ to the current agent-centric frame, giving $B_t^{\mathrm{loc}},C_t^{\mathrm{loc}}$ and $\Delta B_t^{\ell,\mathrm{loc}},R_t^{\ell,\mathrm{loc}}$.
\If{the target pose is covered (no step, $S_t=0$)}
    \State \Return $(\{G_t,B_t^{\mathrm{loc}}\},C_t^{\mathrm{loc}},s)$.
\EndIf
\State $(G,B,C)\gets(G_t,B_t^{\mathrm{loc}},C_t^{\mathrm{loc}})$.

\For{$\ell=1$ \textbf{to} $S_t$}
    \State $s\gets s+1$.
    \Statex \hspace{\algorithmicindent}\textcolor{blue}{$\triangleright$ \textbf{BEV Memory Consolidation}}
    \State Add $(\Delta B_t^{\ell,\mathrm{loc}},R_t^{\ell,\mathrm{loc}})$ to the pending BEV candidates $(\Delta B^{\mathrm{pend}},R_B^{\mathrm{pend}})$, keeping the higher-confidence value per cell.
    \If{$s$ is a multiple of $\tau_B$}
        \State $(B^{\mathrm{keep}},C^{\mathrm{keep}})\gets f_B(B,C)$.
        \State $(B^{\mathrm{new}},C^{\mathrm{new}})\gets i_B(\Delta B^{\mathrm{pend}},R_B^{\mathrm{pend}})$.
        \State $(B,C)\gets(B^{\mathrm{keep}},C^{\mathrm{keep}})\oplus_B(B^{\mathrm{new}},C^{\mathrm{new}})$.
        \State Clear the pending BEV candidates.
    \EndIf
    \Statex \hspace{\algorithmicindent}\textcolor{blue}{$\triangleright$ \textbf{Scene Graph Consolidation}}
    \State Add $(\Delta G_t^\ell,R_t^\ell)$ to the pending graph candidates $(\Delta G^{\mathrm{pend}},R_G^{\mathrm{pend}})$.
    \If{$s$ is a multiple of $\tau_G$}
        \State $\Delta G^{\mathrm{valid}}\gets i_G(G,B,\Delta G^{\mathrm{pend}},R_G^{\mathrm{pend}})$.
        \State $G\gets G+\Delta G^{\mathrm{valid}}$.
        \State Clear the pending graph candidates.
    \EndIf
\EndFor

\Statex \textcolor{blue}{$\triangleright$ \textbf{Dual Memory Output}}
\State $\mathcal{M}_{t+1}\gets\{G,B\}$, $C_{t+1}\gets C$.
\State \Return $(\mathcal{M}_{t+1},C_{t+1},s)$.

\end{algorithmic}
\end{algorithm*}

\section{Training Setup Details}
\label{supp:train_details}
We fine-tune \texttt{Qwen3-VL-8B-Instruct}~\cite{qwen3vl2025}; \texttt{Qwen3-VL-4B-Instruct} is used only in the training-step ablation. Two branches are added to the model: a \emph{map branch} that encodes the BEV map and a \emph{graph branch} that encodes the scene graph. Their outputs are inserted into the language token sequence.

\paragraph{Additional modality branches.}
\begingroup\raggedright
The map branch uses ViT-B/16 (\nolinkurl{google/vit-base-patch16-224-in21k}~\cite{vit-b}) as the map encoder, while the graph branch uses MiniLM-L6-v2 (\nolinkurl{sentence-transformers/all-MiniLM-L6-v2}~\cite{wang2020minilmdeepselfattentiondistillation}) as the graph encoder. Two learnable linear projectors align the extracted map and graph features to the hidden dimension of the language model. Two dedicated special tokens, \texttt{<|map\_pad|>} and \texttt{<|graph\_pad|>}, are added to the tokenizer vocabulary to serve as placeholders for the injected spatial memory features.

\par\endgroup
\paragraph{Map representation.}
Each training sample includes a video sequence, the local BEV map of its scene, and a serialized scene graph. The map is centered on the agent node of the graph, with the agent heading pointing up. When semantic channels are included alongside the 3-channel RGB occupancy rendering, the 40-channel NYU40 one-hot semantic tensor is concatenated channel-wise with the RGB rendering, yielding a 43-channel input tensor. To accommodate this 43-channel input in the pretrained ViT map encoder, its patch-embedding convolution is expanded by retaining the pretrained RGB weights for the first 3 channels and initializing the remaining 40 semantic channels with the channel-wise mean of the original RGB filters.

\paragraph{Graph representation.}
For scene-graph inputs, only the subgraph relevant to the question is serialized, so that it fits the token budget of the graph encoder. The JSON of this subgraph is serialized as text and tokenized with the graph encoder tokenizer, with sequences truncated or padded to a maximum length of 512 tokens. Each graph input is paired with an explicit \texttt{<graph>} placeholder in the prompt so that the projected graph embeddings are inserted at a deterministic position in the multimodal token sequence.

\paragraph{Feature injection into the VLM.}
During the forward pass, the visual backbone processes video tokens as usual, while the map and graph encoders produce separate hidden-state sequences. After dropping the initial classification token, these hidden states are compressed into a fixed token budget via chunk-wise average pooling: by default, each map input is pooled into $K_m=16$ tokens and each graph input into $K_g=64$ tokens. Correspondingly, \texttt{<map>} is expanded into 16 repeated \texttt{<|map\_pad|>} tokens and \texttt{<graph>} into 64 repeated \texttt{<|graph\_pad|>} tokens during text preprocessing. After linear projection to the language model hidden dimension, the map and graph embeddings replace the placeholder embeddings in the autoregressive sequence.

\paragraph{Training data.}
Both training stages use the ScanNet and ScanNet++ subsets of VSI-590K~\cite{yang2025cambrians} with their original questions and answers: 92,145 QA pairs from 1,201 ScanNet scans and 138,701 QA pairs from 856 ScanNet++ scans. Stage~2 also uses the official training split of SQA3D~\cite{ma2023sqa3d}. Each sample consists of a video, a BEV map, a scene graph, and a conversation of user instructions and assistant responses. The video is sampled with the frame budget and resolution given below, the map is passed to the map encoder, and the serialized graph to the graph tokenizer.

\paragraph{Supervision.}
Each conversation contains the markers \texttt{<video>}, \texttt{<map>}, and \texttt{<graph>}, followed by the query. The map and graph markers are expanded to their token budgets, and the video is processed by the video processor of the VLM. The cross-entropy loss is computed only on the assistant response tokens; prompt and multimodal tokens are masked.

\paragraph{Optimization and two-stage schedule.}
Both training stages use DeepSpeed ZeRO-2, the AdamW optimizer, bfloat16 mixed precision with TF32 matrix multiplication, gradient checkpointing, FlashAttention-2, a cosine learning-rate schedule with a warmup ratio of 0.03, and a weight decay of 0.1. Videos are sampled at up to 128 frames per trajectory, with per-frame spatial resolution constrained between $512\times 28^2$ and $1280\times 28^2$ pixels.
\begin{itemize}
\item \textbf{Stage~1 (Modality-branch alignment):} The base VLM (visual tower, multimodal merger, and language model) is completely frozen, and only the newly introduced map encoder, graph encoder, and their linear projectors are optimized for 2,000 steps. We use a learning rate of $2\times 10^{-6}$ for the map and graph encoders and $1\times 10^{-5}$ for both projectors.
\item \textbf{Stage~2 (Joint LoRA adaptation):} Initializing from the Stage~1 checkpoint, we apply LoRA~\cite{lora} (rank $r=16$, scaling factor $\alpha=32$, dropout $0.05$) to the linear layers of the language model while keeping the visual backbone and token embedding layers frozen. The LoRA parameters (base learning rate $5\times 10^{-5}$) are jointly optimized alongside the map and graph encoders ($2\times 10^{-6}$) and their projectors ($1\times 10^{-5}$) for up to 6,000 steps on the VSI-590K subset above together with the official SQA3D training split~\cite{ma2023sqa3d}.
\end{itemize}
The new encoders use a lower learning rate than the LoRA parameters, so they change slowly while the language model adapts to the video, BEV, and graph tokens.

\section{Inference Setup Details}
\label{supp:inference_details}
This section gives the inputs and settings used at inference.

\paragraph{Benchmark inputs.}
Each evaluation sample contains the question, the video, the map and graph, and benchmark metadata. For VSI-Bench, the textual input contains the question and answer options when provided. For SQA3D, the input explicitly concatenates the original situation description and question under the headings \texttt{Situation:} and \texttt{Question:}, following the \texttt{<video>}, \texttt{<map>}, and \texttt{<graph>} modality markers. The answer instruction requests a single word or short phrase. Reference answers are retained for scoring and excluded from the answer-generation prompt. For situation-conditioned source-view selection, the VLM extracts location and orientation references from the situation description and grounds them to scene-graph nodes; the resulting anchors guide the source-view selection described below.

\paragraph{Dual-memory representation and hyperparameters.}
The dual memory maintains two complementary structures:
\begin{itemize}
\item a \emph{scene graph} storing object nodes (node ID, category label, world-frame planar center, oriented footprint extent, confidence score, and NYU40 semantic encoding), the agent pose node, and pairwise spatial relations;
\item a \emph{local BEV map} storing three aligned $161\times 161$ grids at $0.05\,\mathrm{m/cell}$ resolution: binary occupancy, NYU40 semantic category indices, and cell confidence.
\end{itemize}
The update intervals $\tau_B$ and $\tau_G$ are counted in steps (Section~\ref{supp:code}), and we use $\tau_B=1$ and $\tau_G=4$. The cell confidences $C_0$ and $R_t$ are the largest min-max normalized VGGT point confidence among the points rasterized into a cell. The grids are stored in the agent-centric local frame and re-projected whenever the agent pose changes; cells that fall outside the $8.05\,\mathrm{m}\times8.05\,\mathrm{m}$ window after re-projection are dropped. During confidence-aware memory consolidation, historical BEV cell confidence is decayed by a factor of $\gamma = 0.9$ at each BEV update, and cells whose decayed confidence falls below $\tau_{\mathrm{forget}} = 0.25$ are reset. Candidate BEV cells replace existing cells wherever the candidate confidence $R_t$ exceeds the decayed historical confidence. The scene graph is updated every $\tau_G$ steps, and once more when the loop ends for the candidates that are still pending. A candidate object node waits for that update and is committed only if the consolidated BEV memory supports it at that point: the mean consolidated BEV confidence over its projected footprint must exceed the confirmation threshold $\tau_{\mathrm{conf}} = 0.45$, and the consolidated BEV semantic label must agree with the candidate's NYU40 class. VGGT, SAM3, and the registration run once on all generated frames of a rollout. The frames of each step are rasterized into the $\Delta B_t^\ell$ of that step, with cell labels decided by a confidence-weighted vote over the points of its frames, and the detections in these frames form its $\Delta G_t^\ell$. Confirmed object nodes of the same semantic class within a Euclidean distance of $0.75\,\mathrm{m}$ are merged, after which the pairwise spatial relations are updated. The relations are the directional proximity relationships of 3DSSG~\cite{wald2020learning} (left, right, front, behind), stored as \texttt{left\_of}, \texttt{right\_of}, \texttt{in\_front\_of}, and \texttt{behind}.

\paragraph{Target pose prediction and trajectory parameterization.}
The pose prediction in Sec.~\mainref{sec:world-imagination} of the main paper, $(\mathcal{P}_t,p_t^\star)=\mathrm{VLM}_{\theta}^{\mathrm{pose}}(\cdot)$, is grounded on the scene graph. The VLM first extracts the anchors of the question (the standing location, the facing reference, and the queried object) and grounds them to graph nodes; the role definitions in the prompt cover relative-direction, route-planning, and situated QA questions. It then selects the target node. The target pose $p_t^\star$ is placed at the target node, with its heading toward the facing reference when the question names one. It is expressed in the local BEV frame for planning, and the same pose in map coordinates is reported in the answer prompt (Section~\ref{supp:prompt}). The shortest-path planner $\mathrm{Plan}(B_t,p_t^0,p_t^\star)$ converts the path on the BEV map into a sequence of metric navigation primitives: \texttt{move-forward \{meters\}}, \texttt{turn-left \{degrees\}}, and \texttt{turn-right \{degrees\}}.
\paragraph{Source-view selection before world-model rollout.}
Rather than always initiating imagination from the final video frame, the start pose $p_t^0$ is taken at an anchor frame of the observed trajectory, namely the frame whose estimated camera pose best matches the standpoint that the VLM extracts from the question (e.g., ``standing by the chair'' in relative-direction or SQA3D queries); $I(p_t^0)$ is this frame. The observed trajectory also decides whether imagination is needed. If an observed camera pose lies within $1.0\,\mathrm{m}$ in translation and $45^\circ$ in yaw of the target pose $p_t^\star$, the target pose is \emph{covered}: the closest such observed frame is used directly as the extra view and the world model is not called. Otherwise the target pose is \emph{uncovered}, and the planned trajectory relocates the camera from $p_t^0$ to $p_t^\star$ so that the synthesized rollout is geometrically aligned with the question semantics. This is the covered/uncovered split of Table~\mainref{tab:rq3}(a) of the main paper.

\paragraph{World-model conditioning and observer-view selection.}
We use Stable Virtual Camera (v1.1)~\cite{zhou2025seva} as our camera-conditioned world model, configured at $576\times 576$ spatial resolution, $90^\circ$ field of view, $20$ denoising steps, classifier-free guidance scales of $(4.0, 2.0)$ with minimum CFG $1.2$, camera scale $2.0$, frame interval $3$, and output frame rate $8$~FPS. For each rollout, the world model is conditioned on four observed views $\mathcal{I}_{\mathcal{P}_t}$: the frame at the start pose $p_t^0$ together with the three frames at the auxiliary poses $p_t^1,p_t^2,p_t^3$, which give nearby or complementary viewpoints. Symbolic actions are interpolated into dense camera extrinsics along the path. For relative-direction questions, we additionally render a $15^\circ$ orbital sweep around the goal pose and select a sparse $45^\circ$ subset (up to 7 views) as $\tilde{\mathcal{E}}_t$ so that the VLM can inspect surrounding objects across a wide horizontal field of view. For VLM decoding, we use greedy decoding (temperature $0$) with a maximum generation length of 256 tokens and up to 128 sampled video frames.

\paragraph{World model without memory input.}
Row~\#5 of Table~\mainref{tab:component} of the main paper removes the map and graph tokens from every VLM call. The target-selection call receives the video, the question, and the question-grounded anchors as text (node IDs and names, Section~\ref{supp:prompt}), so the VLM chooses the target node among the anchors without reading the map or graph tokens. The answering call receives the video and the imagined views. The geometry reconstructed from the video is still used internally by the planner and the coverage check, but it is not given to the VLM.

\section{BEV Map and Graph Examples}
\label{supp:map}

This section shows examples of the Occupancy Channel and the Semantic Channel of the BEV map. The map has $161 \times 161$ cells of $0.05\,\mathrm{m}$. The agent is at the center of the map, drawn as an upward arrow. When the agent rotates, the map is rotated around the agent, so it stays in the current agent-centric frame.
We call the BEV map short-term memory because it covers only the area around the agent, is updated at every step, and forgets low-confidence cells. The scene graph keeps all object nodes and relations of the scene without decay.

\begin{figure*}[!htbp]
    \centering

    \begin{subfigure}[t]{0.24\linewidth}
        \centering
        \includegraphics[width=\linewidth]{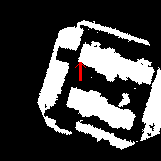}
        \caption{Occupancy Channel from the first viewpoint.}
        \label{fig:bev_map_occ_a-overview}
    \end{subfigure}
    \hfill
    \begin{subfigure}[t]{0.24\linewidth}
        \centering
        \includegraphics[width=\linewidth]{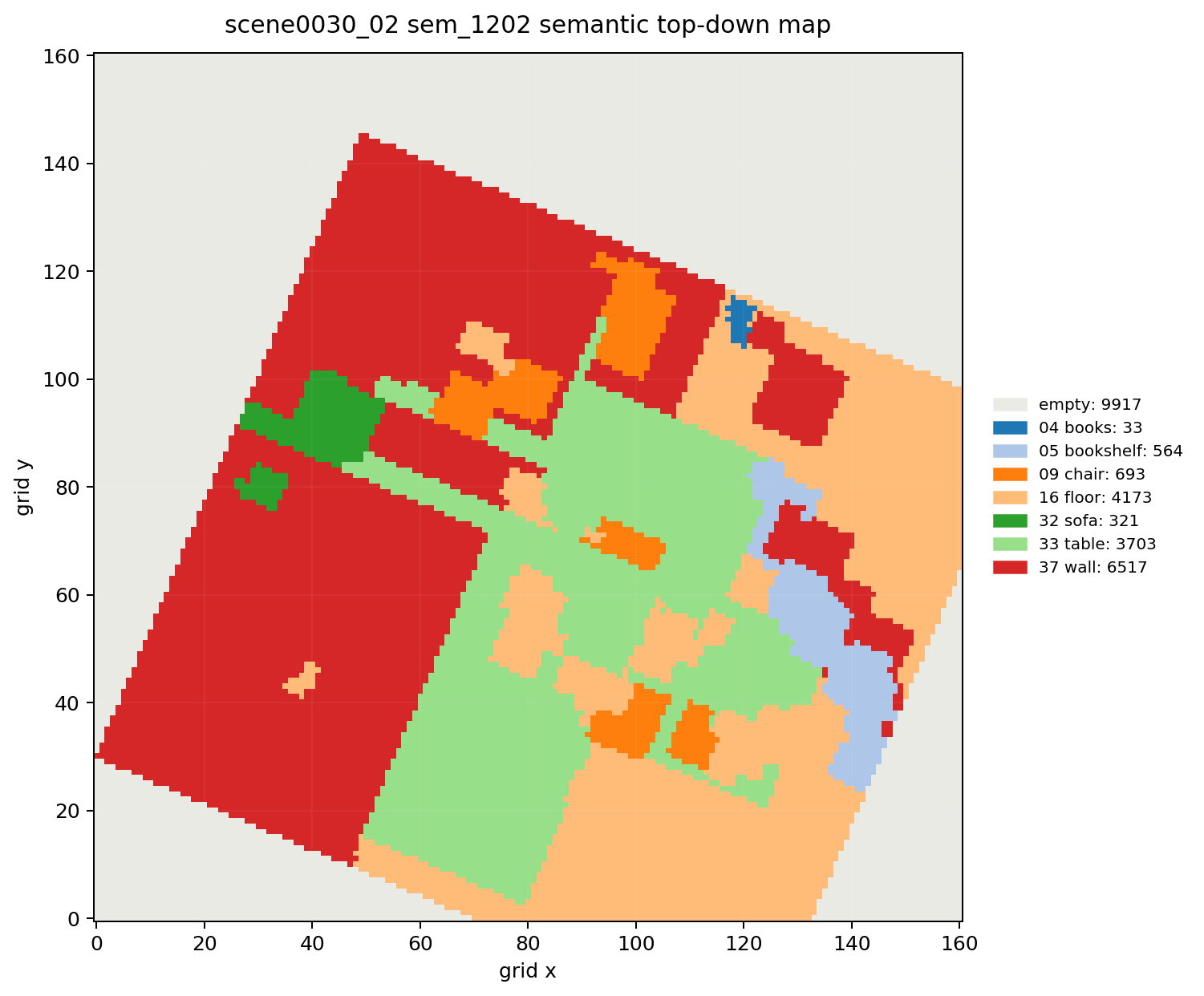}
        \caption{Semantic Channel from the first viewpoint.}
        \label{fig:bev_map_sem_a-overview}
    \end{subfigure}
    \hfill
    \begin{subfigure}[t]{0.24\linewidth}
        \centering
        \includegraphics[width=\linewidth]{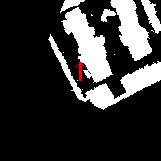}
        \caption{Occupancy Channel from another viewpoint.}
        \label{fig:bev_map_occ_b-overview}
    \end{subfigure}
    \hfill
    \begin{subfigure}[t]{0.24\linewidth}
        \centering
        \includegraphics[width=\linewidth]{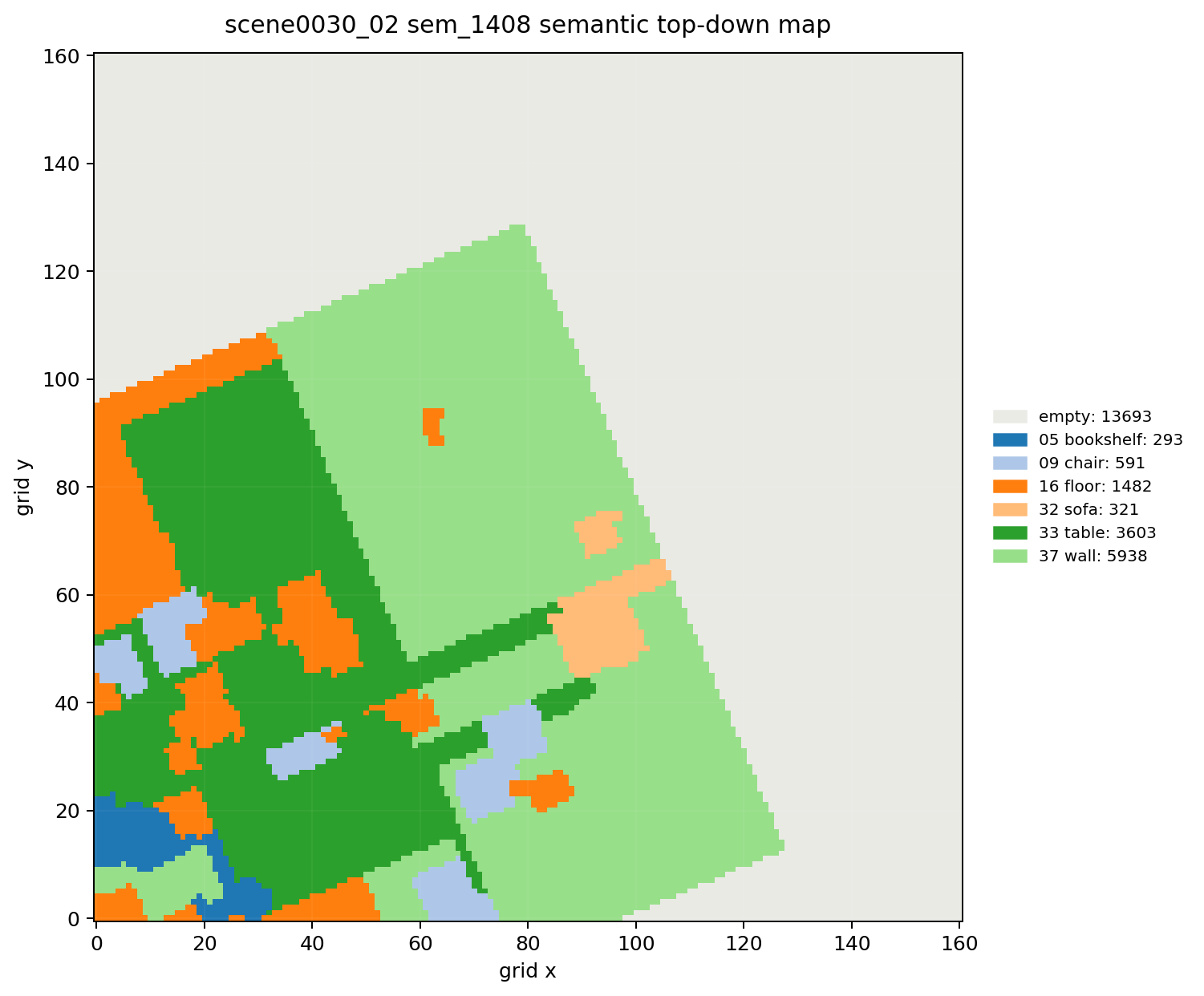}
        \caption{Semantic Channel from another viewpoint.}
        \label{fig:bev_map_sem_b-overview}
    \end{subfigure}

    \caption{Examples of the BEV map representation from two viewpoints. Each viewpoint includes the Occupancy Channel and the Semantic Channel. The BEV map is agent-centric, with the agent located at the map center and its heading aligned upward.}
    \label{fig:bev_map_graph_example-overview}
\end{figure*}

We also visualize the Semantic Channel of the BEV map. For the map encoder, assigned semantic labels are represented by 40-dimensional one-hot vectors; cells without an assigned label use the all-zero vector. For visualization purposes, we assign a distinct color to each semantic category and render the resulting semantic map as a colored grid. Fig.~\ref{fig:bev_map_graph_example-overview} illustrates the Occupancy Channel and Semantic Channel of the BEV map from two different viewpoints.

We also present an example of the scene-graph representation and explain each field below. The schema follows the serialized JSON graph structure used by our dual cognitive memory module for object lookup, viewpoint planning, memory consolidation, and VLM conditioning. The example is abbreviated: further nodes (including \texttt{O01}) are omitted and the semantic vector is shortened.

\begin{lstlisting}[style=appendixcode,keepspaces=false]
{
  "schema_version": "1.1",          // Graph format version.
  "frame_id": 0,                    // Source frame used to initialize/update the graph.
  "timestamp": 0,                   // Time index; unused here.

  "frames": {
    "world": "map",                 // World frame used by pose_w and rel_world.
    "agent": "agent"                // Agent-local frame used by rel_agent.
  },

  "conventions": {
    "units": {
      "distance": "m",              // Distances are measured in meters.
      "angle": "deg"                // Angles are measured in degrees.
    },
    "agent_axes": "x_fwd, y_left",  // Agent-relative x is forward, y is left.
    "bearing_deg": "positive_to_right_of_agent_heading",
                                      // Positive bearing is to the agent's right.
    "yaw_deg": "counter_clockwise_from_world_x"
                                      // Agent/object yaw convention in the map frame.
  },

  "nodes": [
    {
      "node_id": "A0",              // Agent node id; pose updated at re-anchoring.
      "pose_w": {
        "x": 2.51,                  // Agent x coordinate in the map/world frame.
        "y": 4.87,                  // Agent y coordinate in the map/world frame.
        "yaw": -30.79               // Agent heading; used for bearing and FOV tests.
      },
      "fov": {
        "half_angle_deg": 45.0,     // Half field-of-view angle for visibility labels.
        "range_m": 4.0              // FOV range for in_fov computation.
      }
    },
    {
      "node_id": "O00",             // Object node id.
      "name": "chair",              // Raw detector label.
      "type": "chair",              // Canonical semantic class.
      "pose_w": {
        "x": 1.06,                  // Object center x in the map/world frame.
        "y": 4.60                   // Object center y in the map/world frame.
      },
      "extent_w": {
        "w": 0.95,                  // Object footprint width in the world/map frame.
        "h": 0.85,                  // Object footprint height/depth in the world/map frame.
        "yaw": 74.78                // Object footprint orientation.
      },
      "score": 0.80,                // Detection/memory confidence for this object.
      "semantic_one_hot": [0, 0, 0] // NYU40-style semantic one-hot vector, shortened here.
    }
  ],

  "edges": [
    {
      "src": "A0",                  // Source node id.
      "dst": "O00",                 // Destination object node id.
      "type": "agent_object",       // Agent-to-object relation.
      "rel_agent": {
        "range_m": 1.48,            // Agent-object distance.
        "bearing_deg": 138.99,      // Bearing in the agent frame.
        "rel_xy": {
          "x_fwd": -1.12,           // Object x in agent frame; forward is positive.
          "y_left": -0.97           // Object y in agent frame; left is positive.
        },
        "in_fov": false             // Whether object lies inside the agent FOV.
      },
      "qualitative": {
        "sector": "behind",         // Discrete bearing/FOV bucket for text serialization.
        "proximity": "near"         // Discrete range bucket.
      },
      "confidence": 0.80,           // Relation confidence.
      "last_updated_frame": 0       // Last frame that produced/updated this relation.
    },
    {
      "src": "O00",
      "dst": "O01",
      "type": "oo_spatial",         // Object-object spatial relation.
      "rel_world": {
        "delta_xy": {
          "dx": 2.23,               // dst.x - src.x in the world/map frame.
          "dy": -0.84               // dst.y - src.y in the world/map frame.
        },
        "distance_m": 2.38          // Euclidean object-object distance.
      },
      "relation": {
        "primary": "right_of"       // Main spatial predicate used by graph text/reasoning.
      },
      "qualitative": {
        "left_right_world": "right",// Coarse world-frame lateral relation.
        "near_level": "far"         // Coarse distance bucket.
      },
      "confidence": 0.52,
      "last_updated_frame": 0
    }
  ],

  "views_for_vlm": {
    "node_table": [
      "A0 agent pose_w=(2.51,4.87,yaw=-31) fov=+/-45deg range=4m",
      "O00 chair type=chair pose_w=(1.06,4.60) score=0.80"
    ],
    "edge_table": [
      "A0 -> O00 sector=behind range=1.48 bearing=+139 in_fov=0",
      "O00 <-> O01 far d=2.38 right_world"
    ]
                                      // Compact textual summary of nodes and edges.
  }
}
\end{lstlisting}

\providecommand{\caseviewwidth}{0.48\linewidth}
\providecommand{\caserowbreak}{\par\vspace{0.6em}}
\providecommand{\casemapwidth}{0.45\linewidth}
\providecommand{\caseinfowidth}{0.52\linewidth}
\providecommand{\caseinfostyle}{\scriptsize}
\providecommand{\casebreak}{}

\section{Case Study}
\label{supp:case_study}

We show one successful and one failed example. In the successful example, the imagined views and the updated memory let the VLM answer a relative-direction question from a standpoint that no video frame shows. In the failed example, the world model generates false content in a region that the video does not cover, and the gate cannot reject it.

\subsection{Successful Case: Relative Direction}
\label{supp:case_positive_relative_direction}

The question asks for the quadrant of an object relative to a given standpoint and heading, so the objects must be located and then expressed in the frame of that standpoint.

\paragraph{Question.}
\begin{quote}
If I am standing by the chair and facing the refrigerator, is the washing machine to my front-left, front-right, back-left, or back-right?

The directions refer to the quadrants of a Cartesian plane, where I am standing at the origin and facing along the positive $y$-axis.
\end{quote}

\begin{figure}[!htbp]
    \centering

    \begin{subfigure}[t]{\caseviewwidth}
        \centering
        \includegraphics[width=\linewidth]{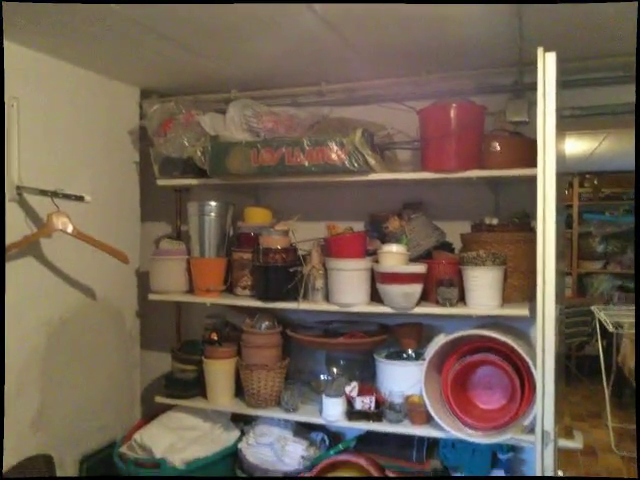}
        \caption{Case1-View1.}
        \label{fig:bev_map_occ_a-case1-input}
    \end{subfigure}
    \hfill
    \begin{subfigure}[t]{\caseviewwidth}
        \centering
        \includegraphics[width=\linewidth]{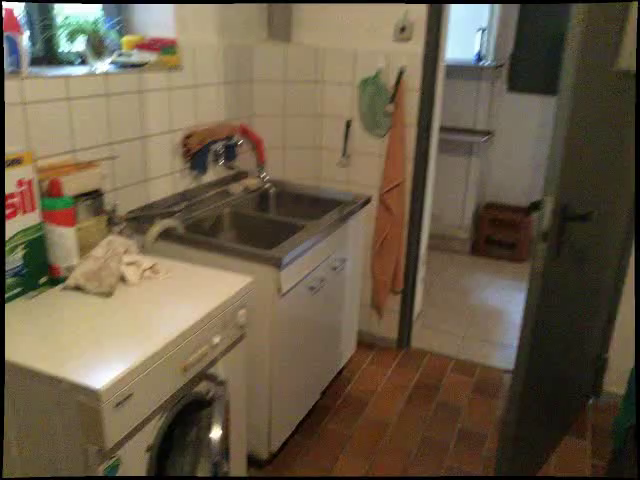}
        \caption{Case1-View2.}
        \label{fig:bev_map_sem_a-case1-input}
    \end{subfigure}
    \caserowbreak
    \begin{subfigure}[t]{\caseviewwidth}
        \centering
        \includegraphics[width=\linewidth]{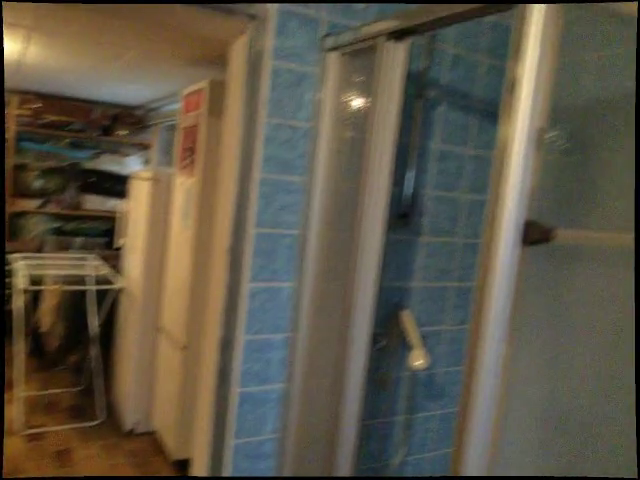}
        \caption{Case1-View3.}
        \label{fig:bev_map_occ_b-case1-input}
    \end{subfigure}
    \hfill
    \begin{subfigure}[t]{\caseviewwidth}
        \centering
        \includegraphics[width=\linewidth]{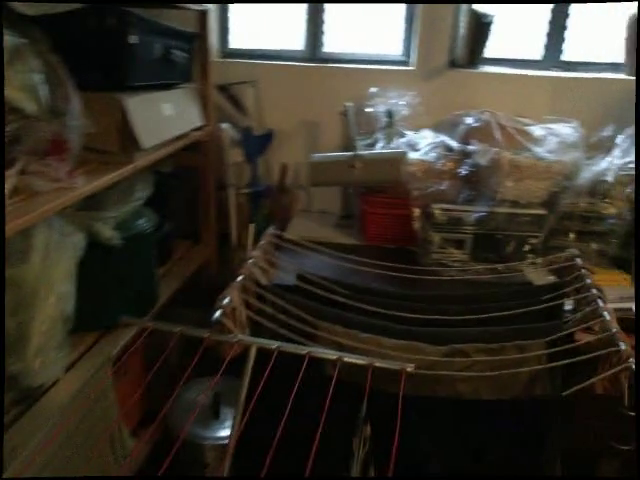}
        \caption{Case1-View4.}
        \label{fig:bev_map_sem_b-case1-input}
    \end{subfigure}

    \caption{Input Video Views.}
    \label{fig:bev_map_graph_example-case1-input}
\end{figure}

\paragraph{Input Video.}
Fig.~\ref{fig:bev_map_graph_example-case1-input} shows four representative frames from the input video. The \textit{chair} (Case1-View1), the \textit{washing machine} (Case1-View2), and the \textit{refrigerator} (Case1-View3) appear in different frames with different camera headings, and no frame shows them from the queried standpoint. Prompting the VLM directly, or using only the initial graph coordinates, gives a wrong direction for this question. Views generated along a path to the chair, ending with a heading toward the refrigerator, show the scene from the queried standpoint.

\begin{figure}[!htbp]
    \centering
    \begin{minipage}[t]{\casemapwidth}
        \vspace{0pt}
        \includegraphics[trim=0 0 280bp 0,clip,width=\linewidth]{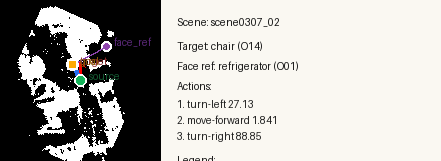}
    \end{minipage}\hspace{0.025\linewidth}%
    \begin{minipage}[t]{\caseinfowidth}
        \vspace{0pt}\caseinfostyle\raggedright
        Scene: scene0307\_02\\
        Target: chair (O14)\\
        Face ref: refrigerator (O01)\\
        Actions:\\
        1. turn-left 27.13\\
2. move-forward 1.841\\
3. turn-right 88.85\\
    \end{minipage}
    \par\smallskip
    {\scriptsize\raggedright Legend: green circle: source; red circle: target object; purple circle: facing reference; orange square: goal pose; blue line: action rollout path.\par}
    \caption{Action list plan visualized on the BEV map.}
    \label{fig:case1}
\end{figure}

\paragraph{Planned action sequence.}
As shown in Fig.~\ref{fig:case1}, the VLM extracts the three objects named in the question and grounds them to graph nodes: the chair to \texttt{O14}, the refrigerator to \texttt{O01}, and the washing machine to \texttt{O17}. The chair is the standing location and therefore the target node, the refrigerator sets the heading, and the washing machine is the queried object, whose direction is evaluated at the target pose.

The planner computes a path from the observed anchor pose to the chair that ends with a turn toward the refrigerator:
\begin{quote}
\texttt{
turn-left 27.13; \\
move-forward 1.841; \\
turn-right 88.85.
}
\end{quote}

\begin{figure}[!htbp]
    \centering

    \begin{subfigure}[t]{\caseviewwidth}
        \centering
        \includegraphics[width=\linewidth]{img/case1-4.png}
        \caption{Observed Anchor.}
        \label{fig:bev_map_occ_a-case1-world-model}
    \end{subfigure}
    \hfill
    \begin{subfigure}[t]{\caseviewwidth}
        \centering
        \includegraphics[width=\linewidth]{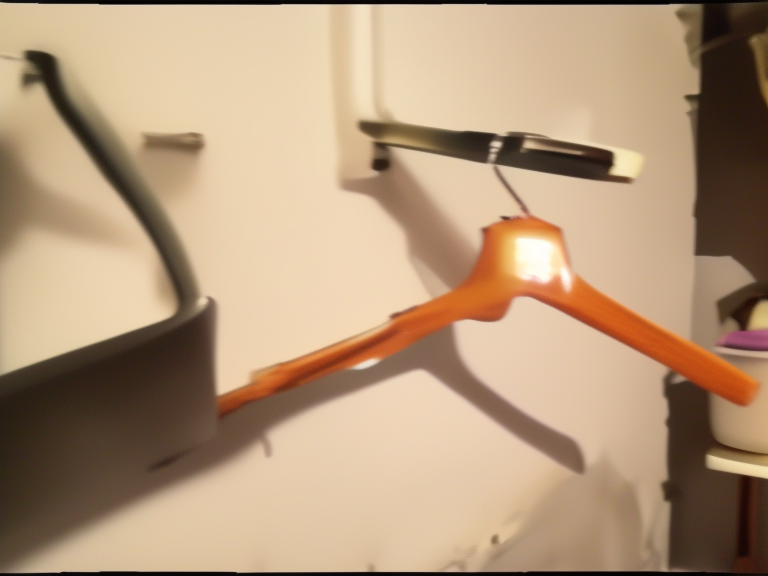}
        \caption{Imagined View1.}
        \label{fig:bev_map_sem_a-case1-world-model}
    \end{subfigure}
    \caserowbreak
    \begin{subfigure}[t]{\caseviewwidth}
        \centering
        \includegraphics[width=\linewidth]{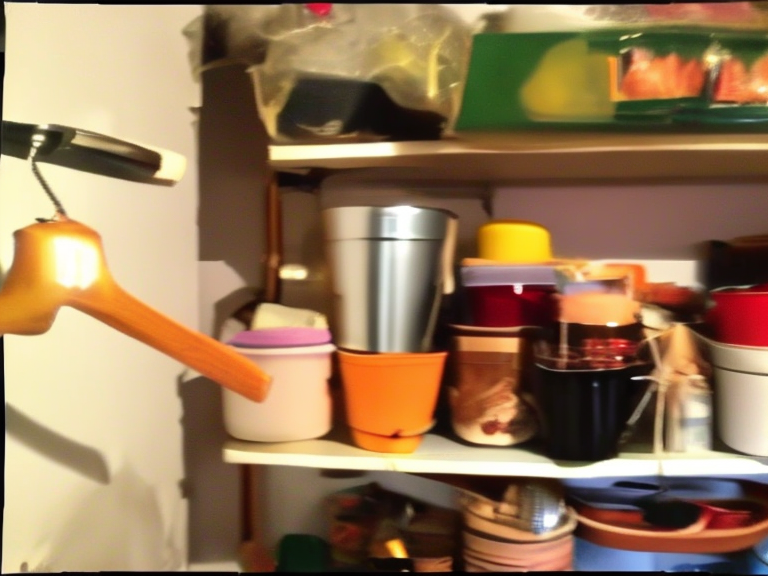}
        \caption{Imagined View2.}
        \label{fig:bev_map_occ_b-case1-world-model}
    \end{subfigure}
    \hfill
    \begin{subfigure}[t]{\caseviewwidth}
        \centering
        \includegraphics[width=\linewidth]{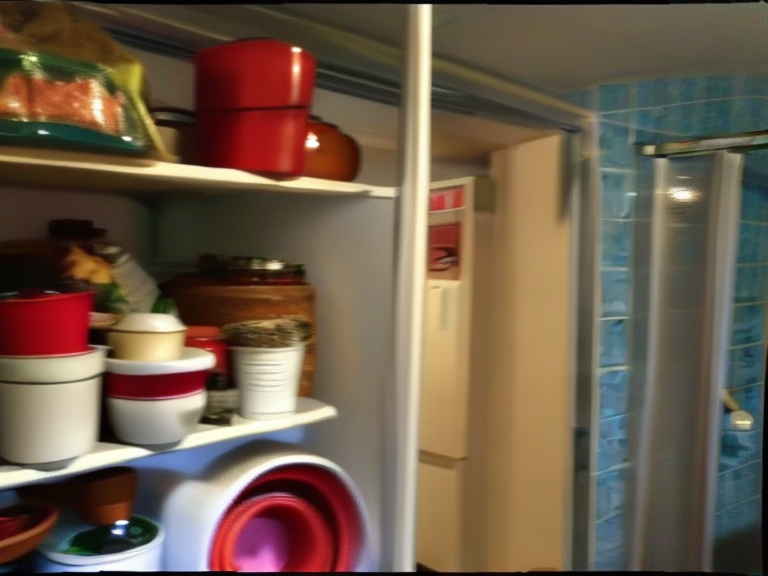}
        \caption{Imagined View3.}
        \label{fig:bev_map_sem_b-case1-world-model}
    \end{subfigure}

    \caption{Observed Anchor and Imagined Views.}
    \label{fig:case1-vis}
\end{figure}

\paragraph{World model imagination.}
The world model renders the views along the action list (Fig.~\ref{fig:case1-vis}): a left turn at the anchor pose, a forward move toward the chair, and a right turn toward the refrigerator. The last view is taken next to the chair, facing the refrigerator, which is the standpoint of the question. The VLM additionally receives the sweep rendered at the goal pose (Section~\ref{supp:inference_details}).

\paragraph{Memory update and VLM answering.}
The candidates from the rollout pass through the memory gates, and the memory is re-anchored at the situation pose: next to the chair, facing the refrigerator. In this frame, as defined by the question, the origin is at the chair and the positive $y$-axis points to the refrigerator. The washing machine lies behind and to the right of the agent, and the VLM answers correctly:
\begin{quote}
\textbf{Back-Right.}
\end{quote}

\casebreak
\subsection{Failure Case: Hallucinated Spatial Evidence}
\label{supp:case_negative_hallucination}

Here the world model generates false content in a region that the video covers poorly, and this content leads to a wrong answer.

\paragraph{Question.}
\begin{quote}
You are a robot beginning at the black desk chair and facing the bookshelf. You want to navigate to the red desk chair. You will perform the following actions (Note: for each [please fill in], choose either 'turn back,' 'turn left,' or 'turn right.'): 1. [please fill in] 2. Go forward until the red desk chair. You have reached the final destination.
\end{quote}

\begin{figure}[!htbp]
    \centering

    \begin{subfigure}[t]{\caseviewwidth}
        \centering
        \includegraphics[width=\linewidth]{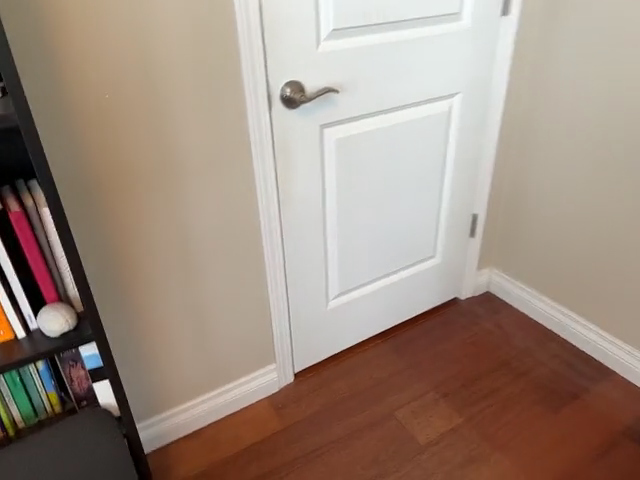}
        \caption{Case2-View1.}
        \label{fig:bev_map_occ_a-case2-input}
    \end{subfigure}
    \hfill
    \begin{subfigure}[t]{\caseviewwidth}
        \centering
        \includegraphics[width=\linewidth]{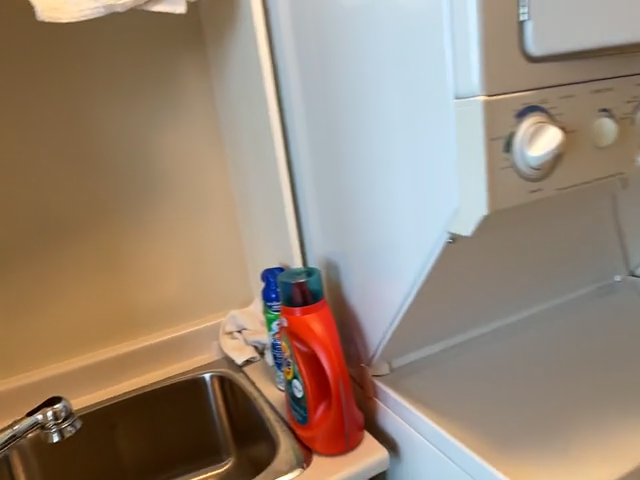}
        \caption{Case2-View2.}
        \label{fig:bev_map_sem_a-case2-input}
    \end{subfigure}
    \caserowbreak
    \begin{subfigure}[t]{\caseviewwidth}
        \centering
        \includegraphics[width=\linewidth]{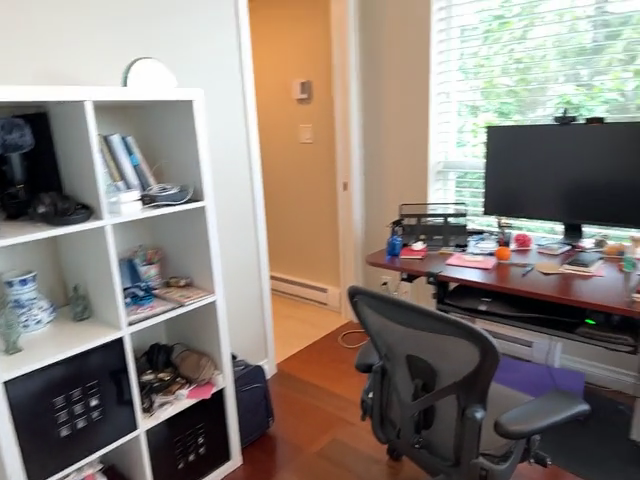}
        \caption{Case2-View3.}
        \label{fig:bev_map_occ_b-case2-input}
    \end{subfigure}
    \hfill
    \begin{subfigure}[t]{\caseviewwidth}
        \centering
        \includegraphics[width=\linewidth]{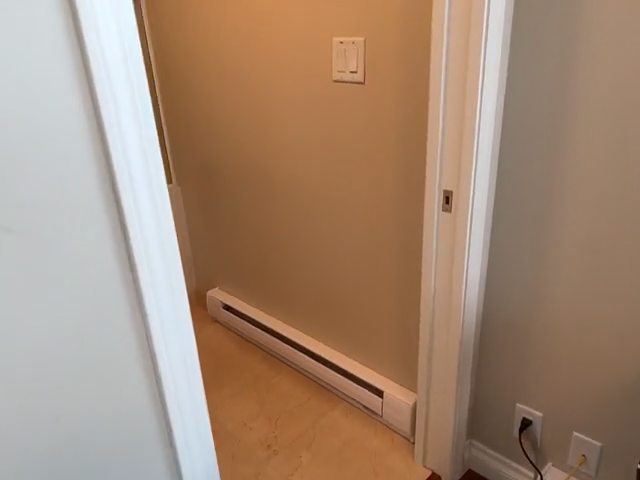}
        \caption{Case2-View4.}
        \label{fig:bev_map_sem_b-case2-input}
    \end{subfigure}

    \caption{Input Video Views.}
    \label{fig:bev_map_graph_example-case2-input}
\end{figure}

\paragraph{Input Video.}
The input video (Fig.~\ref{fig:bev_map_graph_example-case2-input}) provides the initial observations used to construct the memory, where the relevant anchors are the \textit{black desk chair}, \textit{bookshelf}, and \textit{red desk chair}. The region between the black desk chair and the red desk chair is seen in few frames, so its geometry is only weakly constrained by the video.

\begin{figure}[!htbp]
    \centering
    \begin{minipage}[t]{\casemapwidth}
        \vspace{0pt}
        \includegraphics[trim=0 0 280bp 0,clip,width=\linewidth]{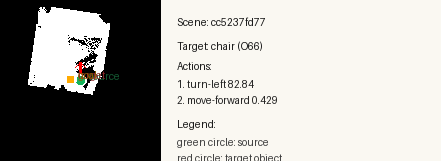}
    \end{minipage}\hspace{0.025\linewidth}%
    \begin{minipage}[t]{\caseinfowidth}
        \vspace{0pt}\caseinfostyle\raggedright
        Scene: cc5237fd77\\
        Target: chair (O66)\\

        Actions:\\
        1. turn-left 82.84\\
2. move-forward 0.429\\
    \end{minipage}
    \par\smallskip
    {\scriptsize\raggedright Legend: green circle: source; red circle: target object; orange square: goal pose; blue line: action rollout path.\par}
    \caption{Action list plan visualized on the BEV map.}
    \label{fig:case2}
\end{figure}

\paragraph{Planned action sequence.}
Given the question and the current scene graph, the VLM predicts a target pose intended to inspect the path toward the \textit{red desk chair} (node \texttt{O66}, Fig.~\ref{fig:case2}), and the planner converts it into the action list:
\begin{quote}
\texttt{
turn-left 82.84; \\
move-forward 0.429.
}
\end{quote}

\begin{figure}[!htbp]
    \centering

    \begin{subfigure}[t]{\caseviewwidth}
        \centering
        \includegraphics[width=\linewidth]{img/case2-4.png}
        \caption{Observed Anchor.}
        \label{fig:bev_map_occ_a-case2-world-model}
    \end{subfigure}
    \hfill
    \begin{subfigure}[t]{\caseviewwidth}
        \centering
        \includegraphics[width=\linewidth]{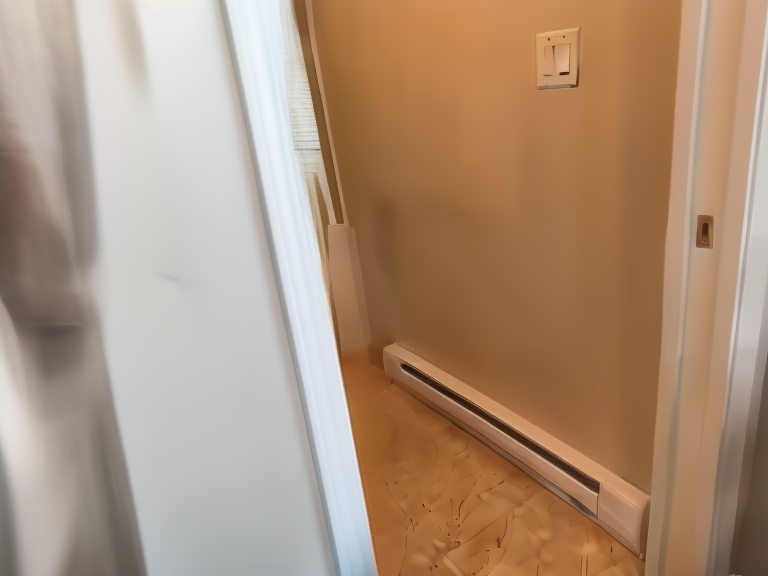}
        \caption{Imagined View1.}
        \label{fig:bev_map_sem_a-case2-world-model}
    \end{subfigure}
    \caserowbreak
    \begin{subfigure}[t]{\caseviewwidth}
        \centering
        \includegraphics[width=\linewidth]{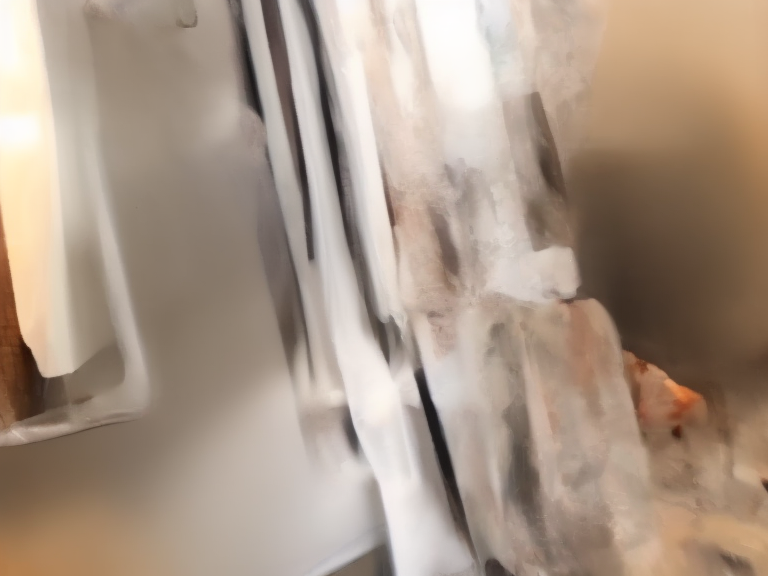}
        \caption{Imagined View2.}
        \label{fig:bev_map_occ_b-case2-world-model}
    \end{subfigure}
    \hfill
    \begin{subfigure}[t]{\caseviewwidth}
        \centering
        \includegraphics[width=\linewidth]{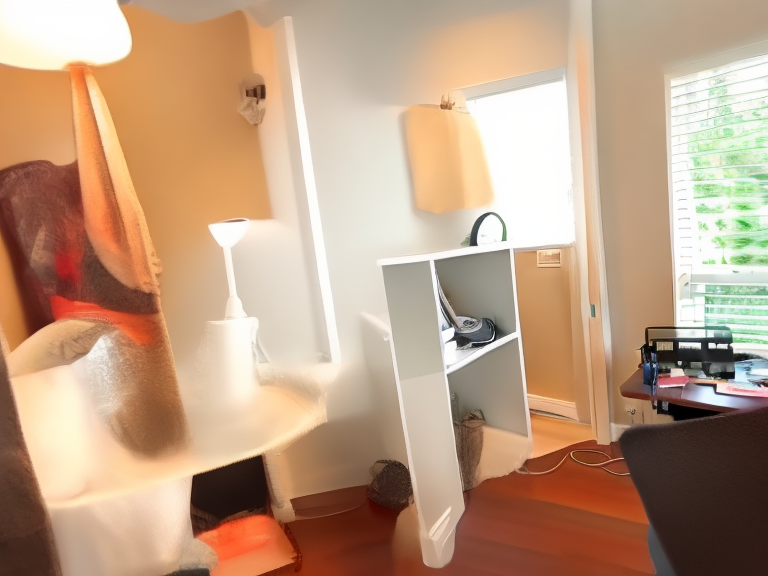}
        \caption{Imagined View3.}
        \label{fig:bev_map_sem_b-case2-world-model}
    \end{subfigure}

    \caption{Observed Anchor and Imagined Views in the Failure Case.}
    \label{fig:bev_map_graph_example-case2-world-model}
\end{figure}

The actions start from the observed frame closest to the \textit{black desk chair} (Observed Anchor in Fig.~\ref{fig:bev_map_graph_example-case2-world-model}), which does not face the \textit{bookshelf}. The turn in the action list is relative to this frame, whereas the answer refers to the heading toward the bookshelf, so the two are not directly comparable. The path itself leads to the \textit{red desk chair}; the error comes from the views generated along it.

\paragraph{World model imagination.}
Following the action list, the world model generates a future observation sequence (Fig.~\ref{fig:bev_map_graph_example-case2-world-model}). The first generated frame agrees with the video. As the camera turns into the weakly observed region (Imagined Views 2--3), the world model generates a distorted chair and background structure that does not exist in the scene.

\paragraph{Memory update and VLM answering.}
The gate rejects candidates that conflict with confident earlier observations. These artifacts lie in cells with zero BEV confidence, so nothing contradicts them, and part of them enters memory. The VLM then predicts:
\begin{quote}
\textbf{Turn Right}
\end{quote}
whereas the ground-truth action is:
\begin{quote}
\textbf{Turn Back}
\end{quote}

\paragraph{Failure analysis.}
The question needs evidence from a region with few views, the world model fills this region with false structure, and no confident memory entry exists there to reject it. Two possible remedies are to generate the same view with several world-model seeds and keep only content that recurs, and to give unobserved cells an explicit uncertainty prior.

\casebreak
\section{Variability Across World-Model Seeds}
\label{supp:statistical_analysis}

\paragraph{Sources of randomness.}
The VLM uses greedy decoding (temperature 0) and adds no sampling randomness. The world model is the only stochastic component, and its seed is fixed within a run. With the data split, checkpoint, prompts, preprocessing, and evaluation protocol fixed, the remaining variability comes from the world-model seed, so we repeat the evaluation with different seeds only.

\paragraph{Repeated-seed evaluation.}
We run the world-model generation with $N=3$ seeds, $\{0, 42, 3407\}$, while keeping all other factors unchanged. The main paper reports the mean performance over these three seeds. This section provides the corresponding standard deviations for the full \ourmethod{} model and for \ourmethod{} without the confidence-aware recurrent memory update (row~\#6 of Table~\mainref{tab:component} of the main paper), the two configurations compared for memory consolidation.

For each metric, given scores $\{x_i\}_{i=1}^{N}$, we compute the mean and sample standard deviation as
\[
\bar{x}=\frac{1}{N}\sum_{i=1}^{N}x_i,\qquad
s=\sqrt{\frac{1}{N-1}\sum_{i=1}^{N}(x_i-\bar{x})^2}.
\]
The $\pm$ values below denote one standard deviation across world-model seeds. They capture inference-time variability induced by world-model stochasticity, rather than training-time variability.

\begin{table*}[!htbp]
\centering
\caption{Repeated-seed results on VSI-Bench. We report mean $\pm$ standard deviation over $N=3$ world-model seeds. The dataset split, model checkpoint, prompts, and evaluation protocol are fixed across all runs.}
\label{tab:repeat_seed_results}
\begin{tabular}{lcccc}
\toprule
Method & Avg. & Rel. Dir. & Route Plan & Appr. Order \\
\midrule
\begin{tabular}[c]{@{}l@{}}LSM-VLM w/o recurrent\\memory update\end{tabular} & 67.1 $\pm$ 0.3 & 74.1 $\pm$ 0.3 & 51.0 $\pm$ 1.4 & 78.3 $\pm$ 0.1 \\
LSM-VLM & 69.2 $\pm$ 0.4 & 82.8 $\pm$ 0.3 & 54.9 $\pm$ 1.7 & 78.3 $\pm$ 0.1 \\
\bottomrule
\end{tabular}
\end{table*}

\paragraph{Results and uncertainty analysis.}
As shown in Table~\ref{tab:repeat_seed_results}, \ourmethod{} consistently outperforms the variant without the recurrent memory update under repeated world-model seeds. The full model improves the overall VSI-Bench average from $67.1 \pm 0.3$ to $69.2 \pm 0.4$, corresponding to a gain of $+2.1$ points. The improvement is especially large on relative direction reasoning, where \ourmethod{} improves from $74.1 \pm 0.3$ to $82.8 \pm 0.3$, and on route planning, where it improves from $51.0 \pm 1.4$ to $54.9 \pm 1.7$. Route planning varies more than the other tasks, likely because its answer depends more directly on the generated rollouts. Appearance order barely changes across seeds, as it depends mainly on the temporal order of the observed video.

\section{Prompt Examples and Token Examples}
\label{supp:prompt}
\subsection{Prompt Examples}
Our inference pipeline uses a two-stage prompting strategy. In the first stage, the VLM receives an egocentric video together with an occupancy map and a scene graph, and predicts the target of world-model imagination by selecting a graph node, from which the target pose $p_t^\star$ is instantiated. The question-grounded anchors listed in the prompt are extracted from the question by the VLM beforehand, once per question, in a text-only call that lists the node IDs and names of the scene graph, and inserted as text. This text-only call is not included in Table~\mainref{tab:runtime_breakdown} of the main paper. In the second stage, after the world model renders the target view and the memory module updates the scene representation, the VLM answers the question using the original video, the retained extra views, and the structured memory.

\paragraph{Stage 1: World Model Planning Prompt.}
\begin{quote}\small\raggedright
\texttt{You are given an egocentric video, an occupancy map, and a scene graph from the same indoor scene.} \\
\texttt{Choose one target object node from the graph that defines where the agent should navigate in order to answer the question.} \\
\texttt{Do not answer the question directly. Prefer the object that provides the most informative viewpoint for reasoning.} \\[.7em]
\texttt{Question:} \\
\texttt{If I am standing by the backpack and facing the door, is the trash bin to my front-left, front-right, back-left, or back-right?} \\
\texttt{Options:} \\
\texttt{A. front-right} \\
\texttt{B. back-left} \\
\texttt{C. back-right} \\
\texttt{D. front-left} \\[.7em]
\texttt{Question-grounded anchors:} \\
\texttt{- standing object: backpack (O14, start-position anchor)} \\
\texttt{- facing object: door (O01, heading anchor)} \\
\texttt{- queried object: trash bin (O22)} \\[.7em]
\texttt{Return JSON only:} \\
\texttt{\{"target\_node\_id":"<graph node id>", "target\_name":"<object name>", "reason":"<short reason>"\}} \\[.7em]
\texttt{This is exploration round 1 of at most 4.} \\
\texttt{Also add the boolean field "explore\_more" to the JSON: true if another viewpoint would still be needed after this one to answer the question, false if this viewpoint is enough.}
\end{quote}

\paragraph{Stage 2: Answer Generation Prompt.}
\begin{quote}\small\raggedright
\texttt{The original video of the scene is attached after the images.} \\
\texttt{These 7 images are predicted future views after navigating to target backpack (O14) and facing door (O01), with counter-clockwise yaw offsets of 0, 45, 90, 135, 180, 225, and 270 degrees from the goal heading.} \\
\texttt{The navigation goal pose in map coordinates is x=2.14, y=1.36, yaw=1.57 rad.} \\
\texttt{Answer the question below using these images together with the updated occupancy map and scene graph when helpful.} \\[.7em]
\texttt{Question:} \\
\texttt{If I am standing by the backpack and facing the door, is the trash bin to my front-left, front-right, back-left, or back-right?} \\
\texttt{Options:} \\
\texttt{A. front-right} \\
\texttt{B. back-left} \\
\texttt{C. back-right} \\
\texttt{D. front-left} \\[.7em]
\texttt{Return only the answer.}
\end{quote}

\subsection{Token Examples}
The Stage~1 prompt above is serialized as follows. Visual tokens and the prompt text are abbreviated:
\begin{quote}\small\raggedright
\texttt{<|im\_start|>user} \\
\texttt{<|vision\_start|>}\allowbreak\texttt{<|video\_pad|>}\allowbreak\texttt{<|vision\_end|>} \\
\texttt{<|map\_pad|> ... <|map\_pad|>} \hfill \texttt{($K_m$ times)} \\
\texttt{<|graph\_pad|> ... <|graph\_pad|>} \hfill \texttt{($K_g$ times)} \\
\texttt{You are given an egocentric video, an occupancy map, and a scene graph from the same indoor scene. ... false if this viewpoint is enough.<|im\_end|>} \\
\texttt{<|im\_start|>assistant}
\end{quote}

\section{Coordinate Conventions, Metric Alignment, and BEV Construction}
\label{supp:coordinate_alignment}

\paragraph{Coordinate conventions.}
We use column vectors and represent each camera pose by a camera-to-world
transformation
\begin{equation}
    \mathbf{T}^{W}_{C_i}
    =
    \begin{bmatrix}
        \mathbf{R}^{W}_{C_i} & \mathbf{c}^{W}_{i} \\
        \mathbf{0}^{\top} & 1
    \end{bmatrix}
    \in \mathrm{SE}(3),
\end{equation}
where $\mathbf{R}^{W}_{C_i}$ maps a vector from camera coordinates to world
coordinates and $\mathbf{c}^{W}_{i}$ is the camera center in the world frame.
The camera frame follows the OpenCV convention: $+x$ points to the image
right, $+y$ points downward, and $+z$ is the optical forward direction.
After alignment, the world frame is right-handed and gravity aligned, with
$\mathbf{u}=[0,0,1]^{\top}$ denoting the upward direction.

\paragraph{VGGT reconstruction, metric scale recovery, and cross-batch alignment.}
The 3D scene geometry and camera poses used to construct the BEV map are reconstructed from the input video by VGGT~\cite{vggt}. We map the VGGT coordinates, in a frame denoted $V$, into a gravity-aligned metric world frame $W$ via a similarity transformation $\mathrm{Sim}(3)$:
\begin{equation}
    \mathbf{p}^{W}
    =
    s_0\,\mathbf{R}_{WV}\mathbf{p}^{V}
    +
    \mathbf{t}_{WV},
    \label{eq:vggt_sim3_point}
\end{equation}
where $s_0>0$ is the metric scale factor, $\mathbf{R}_{WV}\in\mathrm{SO}(3)$ is the gravity-alignment rotation, and $\mathbf{t}_{WV}\in\mathbb{R}^{3}$ is the translation.
To determine $(\mathbf{R}_{WV},\mathbf{t}_{WV},s_0)$ without relying on ground-truth trajectories at test time, we first fit the dominant floor plane $\mathbf{n}_V^{\top}\mathbf{p}^V + d_V = 0$ ($\|\mathbf{n}_V\|_2=1$) from high-confidence VGGT 3D points (with min-max normalized confidence $c\in[0,1]$ and $c \ge 0.5$) using confidence-weighted RANSAC, choosing the sign of $\mathbf{n}_V$ such that the camera centers lie above the floor ($\mathbf{n}_V^{\top}\mathbf{c}_i^V + d_V > 0$). This defines $\mathbf{R}_{WV}$ as the minimal rotation aligning $\mathbf{n}_V$ with the world upward axis $\mathbf{u}=[0,0,1]^{\top}$. Next, using a canonical indoor camera-to-floor height prior $h_{\mathrm{prior}}=1.5\,\mathrm{m}$, we estimate $s_0$ from the median vertical camera-to-floor clearance across frames:
\begin{equation}
    s_0
    =
    \frac{h_{\mathrm{prior}}}{\operatorname{median}_{i}\bigl(\mathbf{n}_V^{\top}\mathbf{c}_i^V + d_V\bigr)}.
    \label{eq:scale_prior}
\end{equation}
If RANSAC yields fewer than $100$ floor inliers, $d_V$ is estimated from the bottom 5th-percentile height of high-confidence points along $\mathbf{n}_V$; if the reconstruction remains degenerate ($\operatorname{median}_{i}(\mathbf{n}_V^{\top}\mathbf{c}_i^V + d_V) < 10^{-3}$), metric memory and active exploration are bypassed in favor of direct video QA. Finally, $\mathbf{t}_{WV}$ shifts the scaled floor plane to $z=0$ and sets the initial camera's horizontal coordinates to $(0,0)$. Imagined rollouts are registered to this frame by Eq.~\eqref{eq:sim3_alignment} and do not re-estimate the scale. The aligned camera poses in the estimated metric reference frame are then given by
\begin{equation}
    \mathbf{R}^{W}_{C_i}
    =
    \mathbf{R}_{WV}\mathbf{R}^{V}_{C_i},
    \qquad
    \mathbf{c}^{W}_{i}
    =
    s_0\,\mathbf{R}_{WV}\mathbf{c}^{V}_{i}
    +
    \mathbf{t}_{WV}.
    \label{eq:aligned_camera_pose}
\end{equation}

When the world model synthesizes an imagined rollout $\tilde{\mathcal{V}}_t$ at round $t$ conditioned on the four observed anchor views $\mathcal{I}_{\mathcal{P}_t}=(I(p_t^0),I(p_t^1),I(p_t^2),I(p_t^3))$, VGGT is applied jointly to the conditioning anchor views and the synthesized frames, producing coordinates in a rollout-local similarity frame $V_t$. To ensure that the candidate updates $(\Delta B_t, \Delta G_t)$ are registered to the same estimated metric reference frame $W$ as the existing memory $\mathcal{M}_t$, we align $V_t$ to $W$ via a closed-form weighted Umeyama $\mathrm{Sim}(3)$ alignment over the four overlapping anchor camera centers $\{\widehat{\mathbf{c}}^{W}_{j}\}_{j=0}^{3}$ and their pixel-aligned high-confidence 3D anchor points $\{\widehat{\mathbf{p}}^{W}_{m}\}_{m\in\Omega_{\mathcal{P}_t}}$. Specifically, because the same four conditioning images $\mathcal{I}_{\mathcal{P}_t}$ are processed in both the initial reconstruction and the rollout reconstruction, each pixel $u$ in anchor view $j$ that passes the confidence threshold in both passes ($c_j^W(u) \ge 0.5$ and $c_j^{V_t}(u) \ge 0.5$) forms a direct one-to-one 3D point correspondence $m=(j,u)\in\Omega_{\mathcal{P}_t}$ between $\widehat{\mathbf{p}}^{W}_{m}$ and $\mathbf{p}^{V_t}_{m}$ without extra feature matching:
\begin{equation}
\begin{aligned}
    & (s_t^{*},\mathbf{R}^{*}_{WV_t},\mathbf{t}^{*}_{WV_t}) ={}
    \operatorname*{arg\,min}_{\substack{s>0,\,
    \mathbf{R}\in\mathrm{SO}(3),\,\mathbf{t}}}
    \\
    &\quad \Bigg(
    \frac{1}{4}\sum_{j=0}^{3}
    \left\|
        \widehat{\mathbf{c}}^{W}_{j}
        -s\mathbf{R}\mathbf{c}^{V_t}_{j}-\mathbf{t}
    \right\|_{2}^{2} \\
    &\qquad + \lambda \sum_{m\in\Omega_{\mathcal{P}_t}} w_m
    \left\|
        \widehat{\mathbf{p}}^{W}_{m}
        -s\mathbf{R}\mathbf{p}^{V_t}_{m}-\mathbf{t}
    \right\|_{2}^{2}
    \Bigg),
\end{aligned}
    \label{eq:sim3_alignment}
\end{equation}
where $w_m = c_m^{V_t} / \sum_{m'\in\Omega_{\mathcal{P}_t}} c_{m'}^{V_t}$ are normalized point-confidence weights and $\lambda=1.0$ balances the normalized camera-center and point-cloud terms. If the anchor point set is degenerate ($|\Omega_{\mathcal{P}_t}| < 30$) or the post-alignment root-mean-square residual exceeds $0.5\,\mathrm{m}$, the rollout alignment is deemed unreliable and the candidates $(\Delta B_t^\ell,\Delta G_t^\ell)$ of every step of round $t$ are empty. Otherwise, applying $(s_t^{*},\mathbf{R}^{*}_{WV_t},\mathbf{t}^{*}_{WV_t})$ maps all imagined 3D points and rollout camera poses into the reference frame $W$ before the frames of each step are rasterized into its $\Delta B_t^\ell$ in the current agent-centric BEV grid.

\paragraph{Heading alignment.}

For an agent pose at time $a$, the camera optical direction in the world
frame is
\begin{equation}
    \widetilde{\mathbf{f}}_a
    =
    \mathbf{R}^{W}_{C_a}
    \begin{bmatrix}0\\0\\1\end{bmatrix}.
\end{equation}
Its horizontal projection and the corresponding right direction are
\begin{equation}
    \mathbf{f}_a
    =
    \frac{
        (\mathbf{I}-\mathbf{u}\mathbf{u}^{\top})
        \widetilde{\mathbf{f}}_a
    }{
        \left\|
        (\mathbf{I}-\mathbf{u}\mathbf{u}^{\top})
        \widetilde{\mathbf{f}}_a
        \right\|_2
    },
    \qquad
    \mathbf{r}_a
    =
    \mathbf{f}_a\times\mathbf{u}.
    \label{eq:agent_axes}
\end{equation}

When the camera points approximately upward or downward, the horizontal
projection of its optical axis becomes ill-conditioned. If
\begin{equation}
    \left\|
        (\mathbf{I}-\mathbf{u}\mathbf{u}^{\top})
        \widetilde{\mathbf{f}}_a
    \right\|_2 < \epsilon,
\end{equation}
we determine the heading using the projected displacement between nearby
camera centers:
\begin{equation}
    \mathbf{f}_a
    =
    \frac{
        (\mathbf{I}-\mathbf{u}\mathbf{u}^{\top})
        (\mathbf{c}^{W}_{a+k}-\mathbf{c}^{W}_{a-k})
    }{
        \left\|
        (\mathbf{I}-\mathbf{u}\mathbf{u}^{\top})
        (\mathbf{c}^{W}_{a+k}-\mathbf{c}^{W}_{a-k})
        \right\|_2
    }.
    \label{eq:trajectory_heading}
\end{equation}
If the camera is also stationary, we use the temporally nearest frame with
a valid horizontal optical direction.

\paragraph{Agent-centered BEV construction.}
After applying Eq.~\eqref{eq:vggt_sim3_point}, the reconstructed points are
expressed in the estimated metric world frame (in meters). For a world point $\mathbf{p}^{W}$, its agent-centered
planar coordinates are
\begin{equation}
    x_{\mathrm{right}}
    =
    \mathbf{r}_a^{\top}
    (\mathbf{p}^{W}-\mathbf{c}^{W}_{a}),
    \qquad
    y_{\mathrm{forward}}
    =
    \mathbf{f}_a^{\top}
    (\mathbf{p}^{W}-\mathbf{c}^{W}_{a}).
    \label{eq:agent_coordinates}
\end{equation}
The graph uses forward-left agent-relative axes, while the BEV uses right-forward axes. For the same agent pose, $x_{\mathrm{right}}=-y_{\mathrm{left}}$ and $y_{\mathrm{forward}}=x_{\mathrm{fwd}}$.
Let the BEV have height $H$, width $W$, and resolution $\rho$ meters per
cell. The corresponding grid indices are
\begin{equation}
\begin{aligned}
    j
    &={}
    \operatorname{round}
    \left(
        \frac{W-1}{2}
        +
        \frac{x_{\mathrm{right}}}{\rho}
    \right), \\
    i
    &={}
    \operatorname{round}
    \left(
        \frac{H-1}{2}
        -
        \frac{y_{\mathrm{forward}}}{\rho}
    \right).
\end{aligned}
    \label{eq:bev_rasterization}
\end{equation}
We use $H=W=161$ and
$\rho=0.05\,\mathrm{m/cell}$, corresponding to an approximately
$8.05\,\mathrm{m}\times8.05\,\mathrm{m}$ local region.

Before rasterization, points outside the valid height interval relative to
the estimated floor ($0.10$--$2.00\,\mathrm{m}$) are removed. A cell is marked as occupied if it
contains at least one valid point whose VGGT confidence exceeds the
geometry threshold. When several points project to the same cell, their
semantic scores are aggregated using confidence-weighted voting.

SAM3 is prompted with a fixed vocabulary of indoor object names, each
mapped to an NYU40 class. Object masks predicted in the image plane are associated with the aligned
VGGT points falling inside each mask. The metric object center is computed
from the robust center of its associated 3D points, while its planar extent
and yaw are obtained by fitting an oriented bounding box on the ground
plane.

\subsection{Metric Actions and World-Model Camera Poses}
\label{supp:action_camera_transform}

A planned action is applied to the aligned metric camera-to-world pose
before the pose is supplied to the world model. Let
$\mathbf{T}^{W}_{C_k}=[\mathbf{R}^{W}_{C_k}\mid\mathbf{c}^{W}_{k}]$ be the
current pose. For a forward motion of $d$ meters, we update
\begin{equation}
    \mathbf{c}^{W}_{k+1}
    =
    \mathbf{c}^{W}_{k}
    +
    d\,\mathbf{f}_{k},
    \qquad
    \mathbf{R}^{W}_{C_{k+1}}
    =
    \mathbf{R}^{W}_{C_k}.
    \label{eq:forward_action}
\end{equation}
For a right turn of $\theta$ degrees, positive rotation is defined as
counter-clockwise around $\mathbf{u}$; therefore, a right turn applies a
negative yaw:
\begin{equation}
    \mathbf{R}^{W}_{C_{k+1}}
    =
    \operatorname{Rot}(\mathbf{u},-\theta)
    \mathbf{R}^{W}_{C_k},
    \qquad
    \mathbf{c}^{W}_{k+1}
    =
    \mathbf{c}^{W}_{k}.
    \label{eq:right_turn}
\end{equation}

For world-model generation, a large action may be divided into multiple
camera frames. We divide the total translation and rotation evenly among
the generated frames.

Any camera normalization internal to the world model is used only for video
generation; memory updates use the metric poses above.

\end{document}